\documentclass{article} % For LaTeX2e
\usepackage{iclr2027_conference,times}

\usepackage{amsmath,amsfonts,bm}

\def\eqref#1{equation~\ref{#1}}
\def\1{\bm{1}}

\DeclareMathAlphabet{\mathsfit}{\encodingdefault}{\sfdefault}{m}{sl}
\SetMathAlphabet{\mathsfit}{bold}{\encodingdefault}{\sfdefault}{bx}{n}

\usepackage[utf8]{inputenc} % allow utf-8 input
\usepackage[T1]{fontenc}    % use 8-bit T1 fonts
\usepackage{hyperref}       % hyperlinks
\usepackage{url}            % simple URL typesetting
\usepackage{booktabs}       % professional-quality tables
\usepackage{amsfonts}       % blackboard math symbols
\usepackage{nicefrac}       % compact symbols for 1/2, etc.
\usepackage{microtype}      % microtypography
\usepackage{xcolor}         % colors
\usepackage{xparse}
\usepackage{etoolbox}
\usepackage{longtable}

\usepackage{amssymb}            % Defines common symbols like \mathbb R
\usepackage{mathtools}          % Extends amsmath, providing common math tools
\usepackage{mathrsfs}           % Enables \mathscr, which can work in cases that \mathcal does not
\usepackage{graphicx}           % For including images
\usepackage{subcaption}         % Allows for the use of subfigures and subcaptions
\usepackage[space]{grffile}     % For spaces in image names
\usepackage{url}                % For displaying URLs
\usepackage{lipsum}             % For placeholder text
\usepackage{cleveref}
\usepackage{microtype}
\usepackage{graphicx}
\usepackage{subcaption}
\usepackage{booktabs} % for professional tables
\usepackage{multirow}
\usepackage{colortbl,xcolor}
\usepackage{subcaption}  % in your preamble, if not already there
\usepackage{amsthm}

\newtheorem{assumption}{Assumption}
\usepackage[most]{tcolorbox}
\usepackage{xcolor}
\usepackage{booktabs}
\usepackage{makecell}
\usepackage{amsmath}
\usepackage{cancel}

\usepackage{thmtools}
\usepackage{hyperref}
\usepackage{cleveref}
\usepackage{wrapfig}
\usepackage{float}

\newcommand{\pairs}[1]{\texttt{pairs}(\ensuremath{#1})}

\crefname{assumption}{Assumption}{Assumptions}
\Crefname{assumption}{Assumption}{Assumptions}

\newtcolorbox{contributionbox}{
  colback=gray!8,
  colframe=black!70,
  boxrule=0.6pt,
  arc=2pt,
  left=6pt,
  right=6pt,
  top=6pt,
  bottom=6pt,
  title=\textbf{Contributions},
  fonttitle=\bfseries,
  coltitle=black,
  colbacktitle=gray!20,
  enhanced,
  breakable
}

\newcommand{\method}{\texttt{CARDPol}\,}

\NewDocumentCommand{\az}{O{} m}{%
  \ifstrequal{#1}{solved}%
    {}%
    {%
      \ifstrequal{#1}{addressed}%
        {\textcolor{olive}{(addressed) AZ: #2}}%
        {\textcolor{purple}{AZ: #2}}%
    }%
}

\title{Control-centric Representation Learning using Action-free Datasets with Distinct Policies}

\author{%
Max Rudolph$^{1,\dagger}$ \quad
Rohan Patel$^{2}$ \quad
Alexander Levine$^{1}$ \quad
Peter Stone$^{1}$ \quad
Amy Zhang$^{2}$\\
$^{1}$Department of Computer Science \quad
$^{2}$Department of Electrical and Computer Engineering\\
The University of Texas at Austin
}

\iclrfinalcopy % Uncomment for camera-ready version, but NOT for submission.
\begin{document}

\maketitle
\begingroup
\renewcommand{\thefootnote}{\ensuremath{\dagger}}
\footnotetext{Correspondence:
\href{mrudolph@cs.utexas.edu}{\nolinkurl{mrudolph@cs.utexas.edu}}}
\endgroup
\lhead{Preprint}
\begin{abstract}
Action- and reward-free data are available in settings such as robot manipulation, video game play, and human egocentric recordings.
Prior work uses these data to learn visual representations for downstream control with limited action-labeled data.
However, time-correlated visual distractions can degrade the representations learned by these methods.
Critically, in many common visual control tasks, a naive encoder cannot distinguish noise from controllable features, leading to poor generalization. 
In this work, we consider action-free trajectories grouped by known data-collection policy within a shared environment.
We introduce \texttt{CARDPol}, a representation-learning objective that predicts policy identity from pairs of observations.
Under appropriate assumptions, we show that the ground-truth endogenous representation minimizes our objective. 
Empirically, our proposed loss learns representations that exhibit reduced sensitivity to time-correlated exogenous noise. 
\texttt{CARDPol} improves distracted LIBERO success by 18.8\% percent on average and DMC video-distraction returns by 39.9\% over the strongest evaluated baseline in each setting. 
On human egocentric video from EgoDex, it achieves the lowest mean wrist-position decoding error, with the closest baseline exhibiting 15\% worse error.
Our results demonstrate that policy identity can provide useful supervision for learning control-relevant representations from high-dimensional observations without action labels. Code can be found \href{https://github.com/maxrudolph1/cardpol}{here}.
\end{abstract}
% \textbf{TODO}
% \begin{enumerate}
    % \item Fix libero table standard deviation
    % \item add in K sweep to appendix
    % \item add in libero forground distractions
    % \item add in libero loss weighting scheme
% \end{enumerate}
\section{Introduction} \label{sec:intro}
Learning to perform control tasks in high-dimensional or visual observation spaces can be challenging due to the difficulty of extracting the often relatively lower-dimensional space of relevant features. A key question in learning policies for the real world is how to efficiently represent these high-dimensional observations such that control can be robust to irrelevant features. One promising paradigm to solve this problem is to rely on offline interaction data in an environment~\citep{schmidt2024learning, ma2022vip, ghosh2023reinforcement, islam2023principled}. For example, in robot navigation, large amounts of egocentric video data are available from real-world environments~\citep{10530418}, collected either by tele-operated robots or by humans. Similarly, in video game environments, countless hours of screen recordings are available from players streaming their gameplay~\citep{baker2022videopretrainingvptlearning, ghosh2023reinforcement}. However, this data is usually passive in nature; the control inputs (i.e., actions) and objectives (i.e., scalar per-step rewards) are unknown. Learning representations for control in this data regime is difficult compared to traditional offline or online settings in which control inputs and objectives can help steer what features are important. This gap makes it difficult to distinguish between meaningful and noise features in passive observations~\citep{misra2024towards}. We consider a setting in which these action-free trajectories are grouped by the policies that generated them. Our goal is to use policy identity as supervision for learning control-relevant representations without observing actions or rewards.
% Visual control requires representations that preserve information about the agent's behavior while suppressing irrelevant variation. Action-free video offers a source of representation-learning data, but the absence of actions and rewards makes it difficult to distinguish endogenous dynamics from time-correlated distractions. We study trajectories grouped by their generating policies and use policy identity as supervision for learning control-relevant representations.

To distinguish control-relevant state from uncontrollable variation, \citet{efroni2022provably} introduced the Exogenous Block Markov Decision Process (Ex-BMDP) framework. In this model, observations contain an endogenous state, whose dynamics depend on the agent’s actions, and an exogenous state, which evolves independently of those actions. We consider data collected by policies that depend only on the endogenous state. The representation-learning goal is to retain information about the endogenous state while reducing sensitivity to exogenous variation.
% To formally distinguish between meaningful versus noisy features of observations in a reward-independent way \citet{efroni2022provably} proposed the Exogenous Block Markov Decision Process (Ex-BMDP) model. In this framework, the observed MDP states have two latent components: an \textit{endogenous} factor and an \textit{exogenous} factor. The endogenous, or \textit{controllable}, state itself evolves as an MDP and it is assumed that an agent takes actions according only to this endogenous component; meanwhile, the exogenous, or \textit{noise} state is simply a Markov chain and is irrelevant to the agent. This factorization is not known \textit{a priori} and the goal of representation learning in the Ex-BMDP framework is to learn an encoder $\phi$ that can factor the full state observations into these two latent components.

\begin{figure}[t]
    \centering
    \begin{subfigure}[b]{0.45\linewidth}
        \centering
        \includegraphics[width=\linewidth]{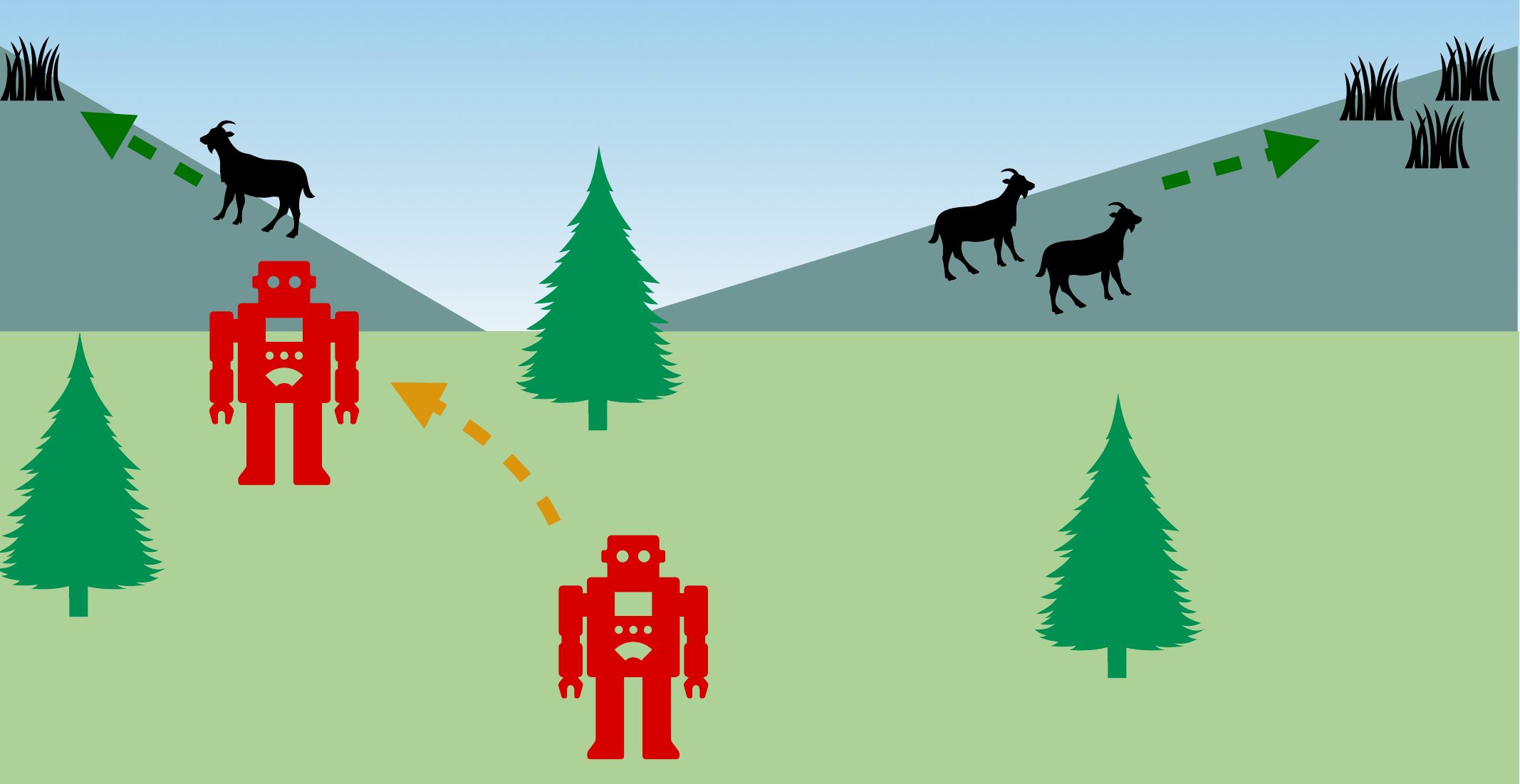}
        \caption{Depiction of two observations of a robot following Policy A}
        \label{fig:policy-a}
    \end{subfigure}\hfill
    \begin{subfigure}[b]{0.45\linewidth}
        \centering
        \includegraphics[width=\linewidth]{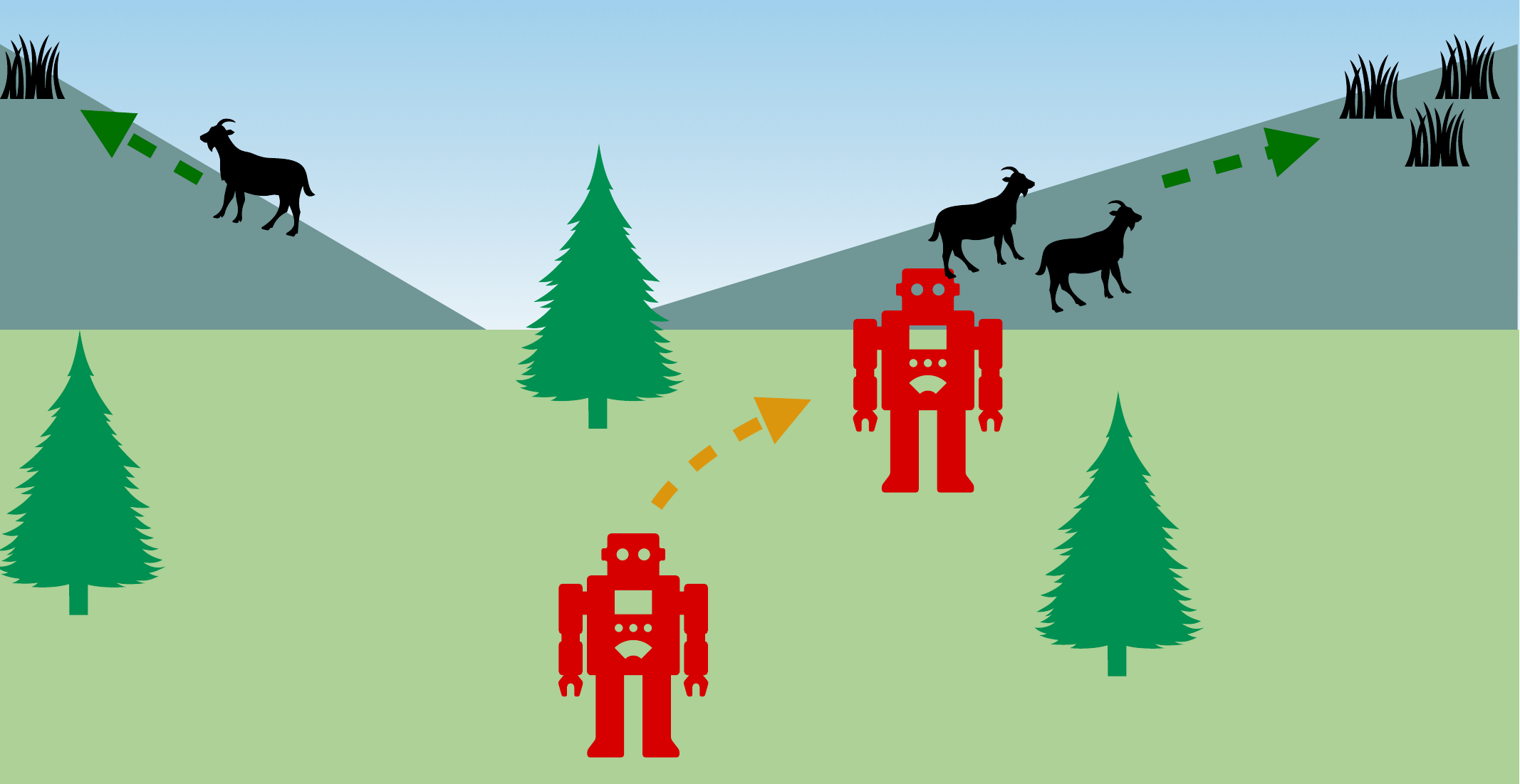}
        \caption{Depiction of two observations of a robot following Policy B}
        \label{fig:policy-b}
    \end{subfigure}
    \caption{The robot in \Cref{fig:policy-a} follows policy A (go left), while the robot in \Cref{fig:policy-b} follows policy B (go right). To classify a trajectory as coming from policy A or B, it suffices to observe the robot's location, ignoring the trees, sky, and goats.}
    \label{fig:policies}
\end{figure}
Popular action-free representation learning methods such as value implicit pre-training (VIP)~\citep{ma2022vip} and intention-conditioned value functions (ICVF)~\citep{ghosh2023reinforcement} do not explicitly distinguish endogenous dynamics from exogenous visual variation.
This can be a major disadvantage in settings where most features of an observation are irrelevant to or uncontrolled by the agent~\citep{islam2023principled, nikulin2025latentactionlearningrequires, garrido2026learninglatentactionworld}. In fact, in the \textit{action-free} offline setting, \citet{misra2024towards} show that without additional assumptions, learning an encoder to factor endogenous and exogenous components is not possible in Ex-BMDPs. However, \citet{levine2025offline} show that with data from two behaviorally-distinct agents it is possible to learn $\phi$ in a provably sample-efficient manner.
With inspiration from the theoretical guarantees of \citet{levine2025offline}, we develop a method for learning control-relevant representations from action-free trajectories collected under distinct policies. 
When policies act in the same environment, their different behaviors provide supervision about the underlying endogenous dynamics. For this supervision to be useful, the policies must act independently of exogenous variation, and distracting visual context must not provide a shortcut for identifying the policy.
% The core idea is that when the environment’s transition dynamics are stationary, differences in the dynamics observed across two agents’ trajectories arise solely from differences in their policies, and therefore should reflect only differences in the endogenous state on which the policies are conditioned.
\Cref{fig:policies} illustrates the intuition: policy A moves the robot left, whereas policy B moves it right. Observing the robot’s movement is sufficient to distinguish these behaviors, without representing changes in the surrounding trees, sky, or animals.

We introduce Controllable Action-free Representations using Distinct Policies (\method), which jointly trains a shared visual encoder and a classifier to predict policy identity from observation pairs. The objective is directly implementable with neural networks and does not require the timestep-specific encoders or discrete-state construction used by CRAFT. Under the assumptions specified in \Cref{sec:method}, we show that minimizing the objective preserves sufficient information to recover the endogenous state. This recovery guarantee concerns the information retained by the representation; we separately evaluate its sensitivity to exogenous variation.

We evaluate \method through downstream control, endogenous-state decoding, and controlled changes to visual distractions. In DeepMind Control Suite~\citep{tassa2018deepmind}, we pretrain encoders on action-free trajectories and evaluate them through offline reinforcement learning with frozen representations. In LIBERO~\citep{liu2023liberobenchmarkingknowledgetransfer}, we jointly optimize \method with target-task behavior cloning, using task identity as a proxy for policy identity. Additional control results are provided for OGBench~\citep{ogbench_park2025}. 
% We also evaluate representations learned from human egocentric video in EgoDex~\citep{hoque2026egodexlearningdexterousmanipulation} through human-pose decoding, using task annotations as policy-class labels. 
We also evaluate pose decoding from representations learned on task-annotated human video in EgoDex~\citep{hoque2026egodexlearningdexterousmanipulation}. The LIBERO and EgoDex experiments test task labels as practical proxies for policy identity.
Our results show that policy-based supervision can support downstream control while retaining endogenous information and reducing sensitivity to distracting visual variation.
% We evaluate \method through frozen-encoder offline RL in DMC, joint representation learning and behavior cloning in LIBERO, and human-pose decoding in EgoDex. Controlled analyses measure endogenous-state decodability and sensitivity to visual distractions; additional control results are provided for OGBench. Together, these experiments evaluate whether policy-based supervision supports control while preserving endogenous information and reducing exogenous sensitivity.
\section{Related Works}
We present literature relevant to 1) learning policies from passive data in the context of reinforcement learning and 2) extracting controllable latent representations from reward-free or action-free data.

\textbf{Learning from Action-free Trajectories}. Pre-training a visual encoder for use in downstream RL tasks is a pipeline used in many settings~\citep{seo2022reinforcement,nair2023r3m,schmidt2024learning,pmlr-v155-schmeckpeper21a,zheng2023semi,misra2024towards, ghosh2023reinforcement, vc2023}. Of particular interest is training representations that are capable of either 1) capturing value functions~\citep{ma2022vip, pmlr-v202-ma23b, ghosh2023reinforcement} or 2) encoding inter-frame variance as a \textit{latent} action~\citep{schmidt2024learning,ye2025latentactionpretrainingvideos, cui2024dynamo}. 
These objectives provide supervision for learning representations without action labels, but do not explicitly distinguish endogenous dynamics from exogenous visual variation. For example, VIP~\citep{ma2022vip} uses temporal relationships between observations to learn a goal-conditioned value representation, while ICVF~\citep{ghosh2023reinforcement} learns intention-conditioned value functions through a successor-measure formulation. Time-correlated distractions can also carry information about these temporal relationships, creating an incentive to represent features that are irrelevant to control. \method instead uses policy identity as supervision, exploiting differences in behavior across policy-partitioned trajectories.
% Without additional assumptions, these models are prone to fail when deployed in the real world because of distracting elements and causal issues~\citep{nikulin2025latentactionlearningrequires}. Methods like value-implicit pre-training (VIP)~\citep{ma2022vip} use temporal distance in video data as supervision for training value functions. Further, intention-conditioned value functions (ICVF)~\citep{ghosh2023reinforcement} take a successor measure perspective to action-free training where the value of being in a  state and reaching a goal is conditioned on a latent intention. Both ICVF and VIP demonstrate their methods as scalable pre-training objectives for visual tasks but work best when changes in visual features are due solely to the agent. The assumption that all dynamic features in an environment are controllable is seldom the case in real-world data~\citep{zhang2021learninginvariantrepresentationsreinforcement}. %%AZ.3.5M: can you restate this final sentence?

\textbf{Extracting Controllable Representations}. In many real-world visual control settings, many features evolve as an uncontrollable Markov chain. To formalize this problem, \citet{efroni2022provably} introduced the Exogenous Block MDP (Ex-BMDP) framework, which has since been explored in the offline setting in numerous works~\citep{misra2024towards, islam2023principled, lamb2023guaranteed, levine2024multistep, levine2025offline}. 
Several of these works propose using a ``multi-step inverse'' model which provably extracts the endogenous state from Ex-BMDPs using a loss function similar to our proposed method~\citep{lamb2023guaranteed,islam2023principled,levine2024multistep}. 
To learn such a mapping, \citet{islam2023principled} introduce ACRO which attempts to predict the action taken at time $t$ conditioned on observations at time $t$ and $t+k$ for some $0<k<K$. Intuitively, ACRO learns a useful representation of Ex-BMDP observations because the only information necessary to predict the action taken by a policy is the endogenous state. Under coverage assumptions and appropriate information bottlenecking, optimizing the multi-step inverse dynamics loss leads to a minimal representation of relevant control information.
However, these prior multi-step inverse approaches assume access to action labels, which \method does not. 
% \citet{misra2024towards} demonstrates that learning to extract the endogenous component $s_t$ from total observation $x_t $ is not possible in general given offline action-free data from a single agent; \citet{levine2025offline} then demonstrated that, when labeled data from multiple agents are available, such an encoder can in fact be learned efficiently. However, the approach in \citet{levine2025offline} has several practical limitations, such as a limited experimental setting without neural network function approximation, and the assumption that the latent endogenous state is discrete with constant initial state.
% It is important to note that the Ex-BMDP is sometimes too restrictive a framework because often real-world policies take actions conditioned upon features that they cannot control.

%%AZ.9.8: Don't reference, just restate what the limitations are. check.

\section{Preliminaries}
\label{sec:prelim}
% We consider a reward-free Exogenous Block Markov Decision Process $\mathcal{M}$, which is a tuple of an observation space $x\in\mathcal{X}$, an action space $a\in\mathcal{A}$, and a probabilistic transition function $\mathcal{T}: \mathcal{X} \times \mathcal{A} \rightarrow P(\mathcal{X})$. The observation can be factored into an endogenous component $s\in\mathcal{S}$ and an exogenous component $e\in\mathcal{E}$ such that the transition $\mathcal{T}(x' | x, a) = \mathcal{T}(e'|e)\mathcal{T}(s' | s,a)$. 
We consider a reward-free Exogenous Block Markov Decision Process (Ex-BMDP) with observation space \(\mathcal{X}\) and action space \(\mathcal{A}\). Each observation \(x \in \mathcal{X}\) is generated from an endogenous state \(s \in \mathcal{S}\) and an exogenous state \(e \in \mathcal{E}\). The latent transition dynamics factor as
\[
P(s',e' \mid s,e,a)
=
P_{\mathrm{end}}(s' \mid s,a)\,P_{\mathrm{exo}}(e' \mid e).
\]
It is assumed that there exists a function $\phi^*:\mathcal{X}\rightarrow\mathcal{S}$ that can map from the observation space to the endogenous state space.
We assume that the behavior policies are exo-free: their action distributions depend only on the endogenous state. Specifically, for any \(x_1,x_2\) satisfying \(\phi^*(x_1)=\phi^*(x_2)\), each behavior policy \(\pi_i\) satisfies \(\pi_i(\cdot\mid x_1)=\pi_i(\cdot\mid x_2)\).
The learner receives \(N\) datasets \(\{\mathcal{D}_i\}_{i=1}^{N}\), where \(\mathcal{D}_i\) contains observation trajectories collected under behavior policy \(\pi_i\). The policy label \(i\) is known for each trajectory, but the policies themselves need not be accessible. The \method objective uses only observations and policy labels; it requires neither action or reward labels nor ground-truth endogenous states.
$\mathcal{D}(\pi_i,k)$ denotes the distribution of \textit{observation pairs}, separated by $k$ steps, collected under $\pi_i$. That is, we can sample $(x_t, x_{t+k}) \sim \mathcal{D}(\pi_i,k)$. 
Our goal is to learn an encoder \(\phi:\mathcal{X}\rightarrow\mathcal{Z}\) that preserves endogenous information useful for downstream control while reducing sensitivity to exogenous variation.
Policy-partitioned trajectories are available in several commonly used control benchmarks. For example, datasets like D4RL~\citep{fu2021d4rldatasetsdeepdatadriven} (e.g., `medium', `expert', `medium-replay', etc.) , ExORL~\citep{yarats2022don} (e.g., `RND', `DIAYN', etc.) , and OGBench~\citep{ogbench_park2025} (e.g., `play', `noise', etc.) provide dataset partitions associated with different data-collection behaviors. Such partitions can provide candidate policy classes, although a partition may contain trajectories generated by multiple behavior policies.
Human-video and robotics datasets also often provide task or behavior annotations~\citep{grauman2022ego4dworld3000hours, damen2020epickitchensdatasetcollectionchallenges, robomimic2021, liu2023liberobenchmarkingknowledgetransfer} that can serve as trajectory partitions, although these labels do not necessarily correspond exactly to policies in the Ex-BMDP sense.

\paragraph{CRAFT~\citep{levine2025offline}.} Our method \method is inspired by and improves upon the method outlined in \citet{levine2025offline}, called CRAFT. At a high level, CRAFT operates on a pair of datasets, each containing action-free trajectories that have been collected by behaviorally distinct agents (called agent $A$ and agent $B$). CRAFT learns a set of transition-conditioned classifiers $\{f_h\}_{h=1}^{H-1}$, one for each timestep $h$, to predict the log-odds ratio of the transition having been generated by agent $A$ or agent $B$. Then, the values of each $f_h$ are used to cluster different observation pairs together. Next, CRAFT learns a series of binary classifiers to de-duplicate the endogenous states in each cluster. Lastly, once the latent endogenous states have been identified, CRAFT learns an encoder $\phi_h$ for each timestep $h$ that takes in an observation and predicts a discrete endogenous state. Further details on CRAFT can be found in \Cref{sec:craft_full}.

In this work we relax several assumptions of CRAFT that make direct application to the continuous-control settings considered here difficult. Accordingly, CRAFT is predicated on the following: 
\begin{enumerate}
    \item Each trajectory must start at identical endogenous states, \textit{which is seldom possible to ensure with passively collected data in continuous state spaces.} 
    \item CRAFT requires discrete and deterministic endogenous dynamics, \textit{which does not hold in the continuous-control environments considered in this work.}
    \item CRAFT requires learning a separate encoder and classifier at each timestep in the trajectories, \textit{which would require training a separate model at each timestep and does not directly match the shared-encoder formulation used in our experiments.} 

\end{enumerate}
One distinct advantage of CRAFT is that it provides explicit sample complexity guarantees, which \method does not. However, these guarantees depend linearly on $\log(|\Phi|)$, where $\Phi$ is the hypothesis class of encoders. When applied to modern deep neural network encoders, such ``parameter counting'' bounds tend to be vacuously large, and do not usefully bound expected performance.

\section{\method: \underline{C}ontrollable \underline{A}ction-free \underline{R}epresentations using \underline{D}istinct \underline{Pol}icies}
\label{sec:method}
\method learns representations by predicting which behavior policy generated a pair of temporally separated observations. We jointly train a visual encoder \(\phi_\theta:\mathcal{X}\rightarrow\mathcal{Z}\), where \(\mathcal{Z}\subseteq\mathbb{R}^{d}\), and a policy classifier \(f_\psi\). The same encoder processes both observations, and the classifier uses their embeddings to predict the policy label associated with the trajectory.
% We introduce an objective with theoretical guarantees for endogenous-state recovery from high-dimensional observations without actions. Our method consists of two learned components: a visual encoder $\phi_\theta:\mathcal{X}\rightarrow\mathcal{Z}$, where $\mathcal{Z}\subseteq\mathbb{R}^d$, and a classifier $f:\mathcal{Z}\times\mathcal{Z}\rightarrow\Delta^{N-1}$. The encoder maps an observation $x\in\mathcal{X}$ to a $d$-dimensional latent representation, while the classifier takes a pair of embeddings $(\phi_\theta(x_t),\phi_\theta(x_{t+k}))$ and predicts which policy induced the trajectory containing the corresponding observation pair.
To construct a training example, we sample a policy label $i$ uniformly from $\{1,\ldots,N\}$, a temporal offset $k$ uniformly from $\{1,\ldots,K\}$, and an observation pair $(x_t,x_{t+k})\sim D(\pi_i,k)$ from a trajectory collected under that policy. We optimize the encoder and classifier jointly using the cross-entropy objective
% Given a set of candidate policies $\{\pi_1,\ldots,\pi_N\}$, we train $\phi_\theta$ and $f$ jointly so that the policy label $i$ can be inferred from observation pairs sampled from trajectories generated by $\pi_i$. The training objective is
\begin{equation}
\begin{split}
\mathcal{L}_\method(f_\psi, \phi_\theta) &=  \mathop{\mathbb{E}}_{\substack{k \sim \mathcal{U}(1,K) \\ i \sim \mathcal{U}(1,N)}}\mathop{\mathbb{E}}_{(x_t, x_{t+k}) \sim \mathcal{D}(\pi_i,k)}\left[-\log f_\psi\left(i \mid \phi_\theta(x_t), \phi_\theta(x_{t+k}); k\right)\right].
\label{eq:cardpol_practical}
\end{split}
\end{equation}
Here, $K$ is the maximum temporal offset and $N$ is the number of policy classes. Uniform sampling over policy labels gives each class equal weight regardless of its dataset size. Gradients from the classification loss update both the classifier and the shared encoder.
% where $\mathcal{D}(\pi_i,k)$ denotes the distribution over observation pairs separated by temporal distance $k$ in trajectories generated by policy $\pi_i$. Here, $N$ is the number of candidate policies and $K$ is the maximum temporal distance considered. We optimize this objective as a cross-entropy loss between the classifier prediction and the policy label $i$.

Our method is related to multi-step inverse dynamics prediction, which has been shown to be an effective technique for filtering out exogenous noise and learning endogenous representations~\citep{islam2023principled, misra2024towards}. 
% Similarly, but without requiring actions, the \method loss learns representations that capture the endogenous features of an observation. 
Similarly, but without requiring actions, the \method objective encourages representations that retain information about the endogenous state. 
% Under the assumptions below, we show that this information is sufficient to recover the endogenous state. To show this, we first introduce two assumptions: noise independence and policy diversity. The noise-independence assumption is the same as the ``exo-free'' policy assumption from \Cref{sec:prelim}, and is common in Ex-BMDP settings. The policy-diversity assumption requires that distinct policies induce distinct actions from the same endogenous state. With these assumptions, we present the following theorem:
Our analysis establishes endogenous-state recoverability under the finite-space, coverage, stationarity, noise-independence, and policy-diversity assumptions formalized in \Cref{sec:theory}. The diversity condition requires policies to induce distinguishable multi-step endogenous transition distributions. Under these assumptions:

\begin{restatable}{theorem}{cardpoltheorem} \label{thm:cardpol}
    The ground-truth encoder $\phi^*$ associated with an Ex-BMDP $M$ minimizes $\mathcal{L}_\method$. Furthermore, \textit{any} encoder $\phi'$ which minimizes $\mathcal{L}_\method$ is at least as representationally powerful as $\phi^*$, in the sense that there exists a function $\sigma$ such that $\forall x,\,\,\sigma(\phi'(x)) = \phi^*(x)$.
\end{restatable} 
\Cref{thm:cardpol} guarantees sufficient information for endogenous-state recovery under its assumptions, but does not require exclusion of exogenous information. Preserving the full observation can also permit optimal classification. The guarantee assumes finite spaces; our continuous-control experiments evaluate the objective empirically.
We constrain representation capacity through dimensional bottlenecks of 256 in DMC and 64 in LIBERO, and separately evaluate endogenous decodability and exogenous sensitivity. We evaluate both frozen-encoder offline RL and joint optimization with behavior cloning; only the latter additionally updates the encoder using action labels. Formal assumptions and proofs are provided in \Cref{sec:theory}.

\section{Experiments}
\vspace{-1em}
Through our experiments we aim to evaluate the general capabilities of \method in action-free settings.
We evaluate downstream control (\Cref{sec:downstream-control}), endogenous-state decoding (\Cref{sec:endo-recovery}), and sensitivity to exogenous variation (\Cref{sec:sensitivity-to-exo}). DMC uses frozen encoders with offline RL, while LIBERO jointly optimizes representation learning and target-task behavior cloning. \Cref{sec:ogbench-results} reports additional frozen-encoder control results on OGBench.
% We ask the following questions \\ \\
% \textbf{Does the representation learned via \method improve upon previous action-free methods when learning to control an agent in distracted environments?}
% We evaluate whether policy-partitioned action-free data improve control when combined with a smaller action-labeled dataset for the target task. In DMC, the action-free data contain trajectories from policies of different proficiency on the same task; we pretrain encoders and freeze them for downstream DrQ+BC training. In LIBERO, we jointly train the representation objective on demonstrations across tasks and behavior cloning on the target task. \Cref{sec:downstream-control} reports these experiments, and \Cref{sec:ogbench-results} provides additional offline RL results using IQL in OGBench. \\ \\
% \textbf{In distracted settings, how well does \method capture the endogenous state $s$ from an observation $x$}? Following \citet{nikulin2025latentactionlearningrequires}, we measure the quality of the learned representations by comparing the performance of supervised decoding from a frozen embedding $\phi_\theta(x)$ to its associated state $s$. See \Cref{sec:endo-recovery}. \\ \\
% \textbf{How sensitive are \method representations to exogenous distractions?} See \Cref{sec:sensitivity-to-exo}. \\ \\

\paragraph{Baselines.}
We compare \method with reconstruction-based objectives (VAE; \citet{kingma2022autoencodingvariationalbayes}, VQVAE; \citet{oord2018neuraldiscreterepresentationlearning}), contrastive learning (CURL; \citet{srinivas2020curlcontrastiveunsupervisedrepresentations}), and value-based objectives (VIP~\citet{ma2022vip} and ICVF~\citet{ghosh2023reinforcement}). These methods use the same visual data but do not use policy labels. 
% To distinguish the contribution of our objective from that of the additional supervision, we also evaluate a policy-contrastive baseline: PolCon, which treats observations from the same policy as positives and observations from different policies as negatives. 
To distinguish the contribution of the objective from that of policy-label supervision, we also evaluate PolCon, a supervised contrastive baseline that treats observations from the same policy as positives and observations from different policies as negatives. Its objective is detailed in \Cref{sec:policy_contrastive_baselines}.

\subsection{Downstream Control}
\label{sec:downstream-control}
We demonstrate downstream control in a locomotion domain, the DeepMind Control Suite (DMC; \citet{tassa2018deepmind}), and a manipulation domain, Libero~\citep{liu2023liberobenchmarkingknowledgetransfer}. 
% Following the setup of other representation learning  methods~\citep{ghosh2023reinforcement, islam2023principled}, we pre-train a representation on a large dataset of action-free trajectories and then train a policy with a smaller action-labeled dataset using the frozen representations. The frozen pre-trained encoder output is used as the input to actor and value networks in two downstream domains. Our method is agnostic to the downstream RL algorithm used to train a policy. \\ \\
\subsubsection{Frozen Representations for Offline RL}
\paragraph{Dataset Creation.}
Due to the incompleteness or unavailability of data in related works~\citep{islam2023principled, lu2023challenges} we construct our own datasets of action-free trajectories for representation pre-training that closely mimic prior works. For each DMC domain, we first train state-based policies using soft actor-critic (SAC)~\citep{haarnoja2018softactorcriticoffpolicymaximum} and save five checkpoints spanning performance levels from near-random to expert; specific checkpoint performance can be found in \Cref{tab:dmc_dataset_return_stats}.
We roll out each checkpoint and render the resulting trajectories under four distraction conditions: 1) \textit{Clean} uses the default rendering; 2) \textit{Static} holds a sampled background image from a subset of DAVIS~\citep{ponttuset20182017davischallengevideo} dataset fixed throughout an episode; 3) \textit{Video} plays a sampled background video from a subset of the DAVIS dataset; and 4) \textit{Hard Video} plays a sampled background video from a larger subset of the DAVIS dataset. The distractions are sampled independently.  Encoder pretraining uses the rendered observations with actions and rewards withheld. For \method, each trajectory is additionally labeled by the checkpoint that generated it.
% We then rollout each checkpoint and render the resulting trajectories with the distractions described in \cref{sec:distractions}. The resulting visual trajectories contain neither actions nor rewards and form the dataset used for encoder pre-training. We also include a For \method, trajectories generated by each checkpoint are assigned a distinct policy label. 
For these results, the pre-training dataset in each domain contains a total of 1.25M transitions by combining 5 individual checkpoint datasets of 250k each. We report results for different dataset compositions in \Cref{sec:dataset_ablation} 
\begin{table*}
\caption{Evaluation performance of an agent trained with an offline RL algorithm using frozen pre-trained encoders. The best result in each row is  bold.}
\centering
\small
\setlength{\tabcolsep}{3pt}
\renewcommand{\arraystretch}{1.15}
\begin{tabular}{@{}llccccccc@{}}
\toprule
\textbf{Env.} & \textbf{Exo.} & {\method{}} & {PolCon} & {VIP} & {ICVF} & {VAE} & {VQVAE} & {CURL} \\
\midrule
\multirow{4}{*}{\textsc{Cheetah}}
& Clean & $\mathbf{523 {\pm} 5}$ & $402 {\pm} 40$ & $411 {\pm} 28$ & $412 {\pm} 13$ & $364 {\pm} 27$ & $131 {\pm} 10$ & $337 {\pm} 17$ \\
& Static & $\mathbf{614 {\pm} 4}$ & $425 {\pm} 15$ & $462 {\pm} 5$ & $510 {\pm} 12$ & $201 {\pm} 11$ & $271 {\pm} 19$ & $\mathbf{602 {\pm} 11}$ \\
& Video & $\mathbf{449 {\pm} 16}$ & $336 {\pm} 26$ & $257 {\pm} 15$ & $301 {\pm} 9$ & $174 {\pm} 9$ & $133 {\pm} 4$ & $357 {\pm} 8$ \\
& Hard-Video & $\mathbf{293 {\pm} 11}$ & $196 {\pm} 13$ & $117 {\pm} 7$ & $218 {\pm} 16$ & $88 {\pm} 0$ & $82 {\pm} 2$ & $150 {\pm} 6$ \\
\midrule
\multirow{4}{*}{\textsc{Walker}}
& Clean & $\mathbf{885 {\pm} 17}$ & $726 {\pm} 21$ & $313 {\pm} 18$ & $\mathbf{883 {\pm} 6}$ & $140 {\pm} 11$ & $148 {\pm} 6$ & $647 {\pm} 34$ \\
& Static & $\mathbf{649 {\pm} 33}$ & $384 {\pm} 44$ & $139 {\pm} 3$ & $254 {\pm} 17$ & $72 {\pm} 3$ & $76 {\pm} 2$ & $132 {\pm} 7$ \\
& Video & $\mathbf{578 {\pm} 8}$ & $378 {\pm} 9$ & $134 {\pm} 7$ & $129 {\pm} 3$ & $101 {\pm} 4$ & $95 {\pm} 2$ & $102 {\pm} 3$ \\
& Hard-Video & $\mathbf{443 {\pm} 5}$ & $354 {\pm} 18$ & $86 {\pm} 5$ & $123 {\pm} 8$ & $81 {\pm} 6$ & $72 {\pm} 1$ & $74 {\pm} 2$ \\
\bottomrule
\end{tabular}
\label{tab:dmc_drqbc_downstream_rl_shift}
\end{table*}
\paragraph{Experimental Methodology.}
We follow the experimental protocol of \citet{islam2023principled}, where applicable. We first pre-train the representation on the action-free visual dataset and then freeze the learned encoder for downstream policy training. For all methods, we use an encoder network based on the DrQ+BC~\citep{lu2023challenges} architecture, followed by a linear projection to a 256-dimensional representation; this 256-dimensional embedding constitutes the information bottleneck of our model. 
After pretraining, we freeze the encoder and train DrQ+BC on
$250$k expert transitions per domain with action and reward labels. We choose to use $250$k expert transitions because prior work~\citep{lu2023challenges, islam2023principled} has shown that between $100$k and $500$k expert transitions demonstrate strong performance.
These expert observations are also included in the 1.25M-transition
pretraining dataset, where their action and reward labels are
withheld. All methods use the same datasets and downstream training
budget, providing a controlled comparison of representation
objectives under this protocol.
% The downstream policy is trained using DrQ+BC~\citep{lu2023challenges} on a smaller action-labeled dataset containing 250k expert transitions per domain. All representation-learning methods use the same 1.25M-transition pretraining dataset, with actions and rewards withheld. Downstream DrQ+BC training uses 250k expert transitions with action and reward labels.
% This pipeline closely mimics that in \citet{islam2023principled}, except these pre-training datasets are larger and do contain actions. 
% In \Cref{tab:dcs-main}, we report cumulative episodic return as the mean and standard error over $4$ seeds.
\paragraph{Results.} 
\Cref{tab:dmc_drqbc_downstream_rl_shift} shows that \method achieves the highest mean return in every evaluated condition. Its advantage varies across settings: CURL performs similarly in static Cheetah, and ICVF performs similarly in clean Walker, whereas \method has a larger advantage in clean Cheetah and several distracted settings. 
% Across the Video and Hard-video conditions, \method  achieves approximately $1.3$–$4.3\times$ the return of the strongest baseline in each condition. 
Across the Video and Hard-video conditions, \method achieves 25--53\%  higher mean return than the strongest evaluated baseline in each condition.
These results support the use of policy-based supervision for learning representations that remain useful for control under dynamic visual distractions.
\method uses policy labels to identify features relevant to the observed agents' decision-making, which helps separate controllable structure from distracting visual dynamics. \method also achieves higher mean return than PolCon in all eight conditions. Because PolCon uses the same policy labels, encoder, pretraining data, and optimization settings, this comparison supports the benefit of CARDPol's objective beyond access to policy-label supervision alone in this setting.

\subsubsection{Joint Representation Learning and Behavior Cloning}
\label{sec:libero}
We next evaluate whether \method improves policy learning when optimized jointly with behavior cloning, using action-free demonstrations from other tasks as additional representation-learning data.
\paragraph{Datasets.}
We evaluate on three task suites from the LIBERO benchmark: LIBERO-Spatial, LIBERO-Object, and LIBERO-Goal, each containing 10 simulated robot manipulation tasks. The suites emphasize different forms of generalization: Spatial varies spatial relationships, Object varies the manipulated objects, and Goal varies the desired manipulation goals.
For our experiments, we group demonstrations by task and use task identity as a proxy for policy identity.
We use the RGB observations from LIBERO’s \texttt{agentview\_image}. For the \textbf{Clean} setting, we use the nominal LIBERO observation. For the \textbf{Video} setting, we play a random video from the EPIC-KITCHENS~\citep{damen2020epickitchensdatasetcollectionchallenges} dataset beside (i.e., horizontally concatenated to) the main visual observation.
% Generated by scripts/parse_final_results.py on 2026-10-03T15:46:45.314178-05:00
% Groups: bc-vanilla-baseline_img_cam-agent, bc-vanilla-baseline_img_cam-agent_distract, bc-cardpol-baseline_img_cam-agent, bc-cardpol-baseline_img_cam-agent_distract, bc-vip-baseline-better-weight-rerun_img_cam-agent, bc-vip-baseline-better-weight-rerun_img_cam-agent_distract, bc-vae-baseline_img_cam-agent, bc-vae-baseline_img_cam-agent_distract, bc-vqvae-baseline_img_cam-agent_vqvae, bc-vqvae-baseline_img_cam-agent_distract_vqvae, bc-curl-baseline_img_cam-agent, bc-curl-baseline_img_cam-agent_distract, bc-supcon-baseline_img_cam-agent, bc-supcon-baseline_img_cam-agent_distract, bc-icvf-weight-rerun2_img_cam-agent, bc-icvf-weight-rerun2_img_cam-agent_distract
% Metric source: metrics_summary
\begin{table}[t]
\centering
\caption{LIBERO image-only success rate in \% (mean $\pm$ SEM over 10 tasks; 5 seeds per task). Best result in each row is bold.}
\label{tab:final_results_metrics_summary}
% Scores are wandb \texttt{run.summary} values from \texttt{metrics\_summary.csv}.
\setlength{\tabcolsep}{2.5pt}
\renewcommand{\arraystretch}{1.12}
\begin{tabular}{@{}lcccccccc@{}}
\toprule
 & No Rep. & \method & PolCon & VIP & VAE & VQ-VAE & CURL & ICVF \\
\midrule
\multicolumn{9}{l}{\textbf{Goal}} \\
Clean & 69.6$\pm$9.1 & \textbf{77.4}$\pm$5.3 & 70.8$\pm$5.9 & 66.4$\pm$8.8 & 50.8$\pm$7.1 & 57.4$\pm$7.4 & 65.8$\pm$7.3 & 71.8$\pm$4.4 \\
Video & 57.8$\pm$8.4 & \textbf{69.2}$\pm$7.6 & 65.4$\pm$6.2 & 59.6$\pm$8.2 & 52.0$\pm$7.1 & 52.2$\pm$6.2 & 3.0$\pm$1.5 & 62.0$\pm$7.9 \\
\cmidrule(lr){1-9}
\multicolumn{9}{l}{\textbf{Object}} \\
Clean & 68.2$\pm$8.0 & 71.2$\pm$6.9 & 73.0$\pm$5.1 & 65.1$\pm$5.5 & 49.2$\pm$4.6 & 51.8$\pm$6.2 & \textbf{73.2}$\pm$5.8 & 67.6$\pm$7.0 \\
Video & 51.4$\pm$3.7 & \textbf{64.6}$\pm$3.0 & 59.0$\pm$5.1 & 54.1$\pm$4.9 & 49.6$\pm$4.7 & 46.6$\pm$4.7 & 0.8$\pm$0.3 & 54.0$\pm$4.8 \\
\cmidrule(lr){1-9}
\multicolumn{9}{l}{\textbf{Spatial}} \\
Clean & 50.8$\pm$9.0 & 52.6$\pm$9.6 & \textbf{59.6}$\pm$7.9 & 55.4$\pm$9.9 & 34.8$\pm$5.5 & 33.4$\pm$5.8 & 52.8$\pm$8.9 & 49.2$\pm$7.7 \\
Video & 46.8$\pm$9.6 & \textbf{51.6}$\pm$7.7 & 49.2$\pm$9.4 & 45.6$\pm$8.0 & 35.4$\pm$6.9 & 33.8$\pm$9.1 & 4.4$\pm$1.5 & 48.8$\pm$8.8 \\
\bottomrule
\end{tabular}
\end{table}

\paragraph{Experimental Methodology.}

We use the ViLT policy from the LIBERO benchmark suite~\citep{liu2023liberobenchmarkingknowledgetransfer} as our backbone: a per-timestep spatial transformer over image patches followed by a causal temporal transformer, mapping stacked camera observations to actions. We treat the spatial transformer's per-timestep output (i.e., its representation prior to temporal aggregation) as our representation $\phi(x_t)$; in these experiments, we use the default embedding size of 64. Each training step draws two batches from the same demonstration pool: a focused batch, restricted to a target task, trains the standard behavior-cloning loss $\mathcal{L}_{\text{BC}}$; a mixed batch, drawn across the full task distribution, supplies a representation loss $\mathcal{L}_\text{rep}$ computed on the 64-dimensional output of spatial representations $\phi(x_t) \in \mathbb{R}^{64}$ produced by the same spatial transformer. The total training objective is $\mathcal{L} = \mathcal{L}_\text{BC} + \lambda\mathcal{L}_\text{rep}$.

The two losses are backpropagated through the network. Gradients from the behavior-cloning loss $\mathcal{L}_\text{BC}$ flow into the transformer backbone and the action head. The representation loss $\mathcal{L}_\text{rep}$ updates the spatial encoder and its associated auxiliary head, but does not update the behavior-cloning action head. For each dataset, we train separate BC policies focused on each task where action labels are only available for that one task. This is done across each task in each dataset. 
For each task and training seed, we evaluate the trained policy over 50 rollouts. \Cref{tab:final_results_metrics_summary} reports success rates averaged across the ten tasks in each suite, with standard errors computed across the tasks. We use five training seeds per task, giving 2,100 training runs across seven methods and six suite variants.
% Each cell in \Cref{tab:libero_results_main} represents the mean and standard error of the success rate of 50 rollouts across all the 10 tasks with 4 seeds per task. The table is comprised of 1,680 total runs (10 tasks $\times$ 7 methods $\times$ 6 suite variants  $\times$ 5 seeds).
We selected $\lambda$ per method from a limited  grid search over candidate values in $\{0.0, 0.001, 0.01, 0.1, 1.0\}$, choosing the highest success on distracted tasks. 
Zero weight (\(\lambda=0\)) corresponds to the separately reported No Rep.\ baseline. 
See \Cref{sec:libero_data} for training settings.

\paragraph{Results.}
In the \textbf{Video} conditions, adding \method improves mean success over the No Rep. baseline by 11.4, 13.2, and 4.8 percentage points on Goal, Object, and Spatial, respectively. It also achieves the highest mean success among the representation objectives, exceeding the strongest alternative by 7.2, 10.5, and 2.8 percentage points. In the \textbf{Clean} conditions, performance remains competitive with the strongest baselines. These results support using \method as an auxiliary objective during action-supervised policy learning.

\vspace{-1em}
\subsection{Endogenous Information Recovery}
\label{sec:endo-recovery}
\subsubsection{State Decoding in DMC}
\label{sec:state-decoding-dmc}
We test how well \method extracts the controllable, proprioceptive state from visual observations.
Following \citet{nikulin2025latentactionlearningrequires}, we freeze each learned encoder and train a state decoder, implemented as a 2-layer MLP, to predict the normalized ground-truth proprioceptive state from its corresponding observation's embedding.
In \Cref{fig:linear-probing}, we report the mean squared error on held-out validation images, where an error of $0$ indicates perfect decoding.
Across distraction settings, \method (in green) consistently achieves among the lowest errors.
While most baselines achieve similarly low decoding validation loss in the \texttt{clean} setting, their decoding performance degrades as the distractions become more dynamic.
These results indicate that endogenous information remains more readily decodable from \method representations under dynamic distractions using the chosen probe. They do not determine whether the representations also retain exogenous information, which we evaluate separately in \Cref{sec:exo-ignore}.
% This suggests that these baselines encode dynamic distractors alongside the controllable state, whereas \method remains comparatively stable as distraction complexity increases.

\subsubsection{Human-Pose Decoding in EgoDex}
\label{sec:egodex}
% We evaluate \method on human egocentric video, providing evidence that the objective can be trained on visual data outside the simulated control benchmarks considered above.
We next test whether the objective remains useful on human egocentric video, where task annotations provide policy-class proxies rather than identities of fixed data-collection policies.
We apply \method as a representation learning objective on the EgoDex dataset~\citep{hoque2026egodexlearningdexterousmanipulation}, a large-scale video dataset of 829 hours of real-world human manipulation with ground truth 3D hand and finger tracking. The dataset includes $338$k trajectories covering $194$ language-labeled tasks. Our experiments use a subset covering $111$ task classes, with task annotations supplying policy-class labels. \Cref{sec:egodex_data} describes the subset and data partitions. We train ResNet18~\citep{he2015deepresiduallearningimage} encoders using \method and baselines. 
After representation pretraining, we freeze each encoder and train an MLP pose decoder on a separate labeled partition. We evaluate this decoder on the observations used for encoder pretraining, whose pose labels were not used to train either the encoder or the decoder. Thus, evaluation observations are unseen by the decoder but have been observed during encoder pretraining.
In \Cref{fig:egodex-main}, we report mean squared error for predicting 3D wrist positions in the camera frame of the action-free training data. 
\method achieves the lowest mean pose-decoding error among the evaluated methods, with VAE providing the closest baseline.
These results support the application of \method to human egocentric video containing natural scene variation and camera motion. The experiment does not isolate the contribution of camera motion to the differences between methods.
% The left bar in the plot demonstrates that \method learns a representation that can achieve a $16\%$ lower pose-decoding error than the next best baseline (VIP) on this evaluation. 
% This setting does not explicitly have distractions outside of the natural background movement in the videos. The videos in the dataset contain a large amount of camera movement due to the nature of their collection, and better pose-decoding in from these videos might indicate that camera motion due to egocentric motion can also harm performance of other action-free pre-training methods. 
%%AZ.9.21: did you try this as pre-training for downstream control? Do you plan to?
% \todo{add hparam details, add linear probe details}

% \begin{figure}
%     \centering
%     \includegraphics[width=0.9\linewidth]{figures/egodex/egodex_eval_only_mse.pdf}
%     \caption{Mean squared error of human-pose estimation using \method. Percentage over each bar is degredation of performance compared to \method.}
%     \label{fig:egodex_main}
% \end{figure}

\subsection{Sensitivity to Exogenous Variation}
\label{sec:sensitivity-to-exo}
\subsubsection{Matched-Distractor Representation Analysis}
\label{sec:exo-ignore}
\begin{figure}[t]
    \centering
    \begin{subfigure}[t]{0.47\linewidth}
        \centering
        \caption{Mean squared error of state decoding on validation set of unseen observations.}
        \includegraphics[width=\linewidth]{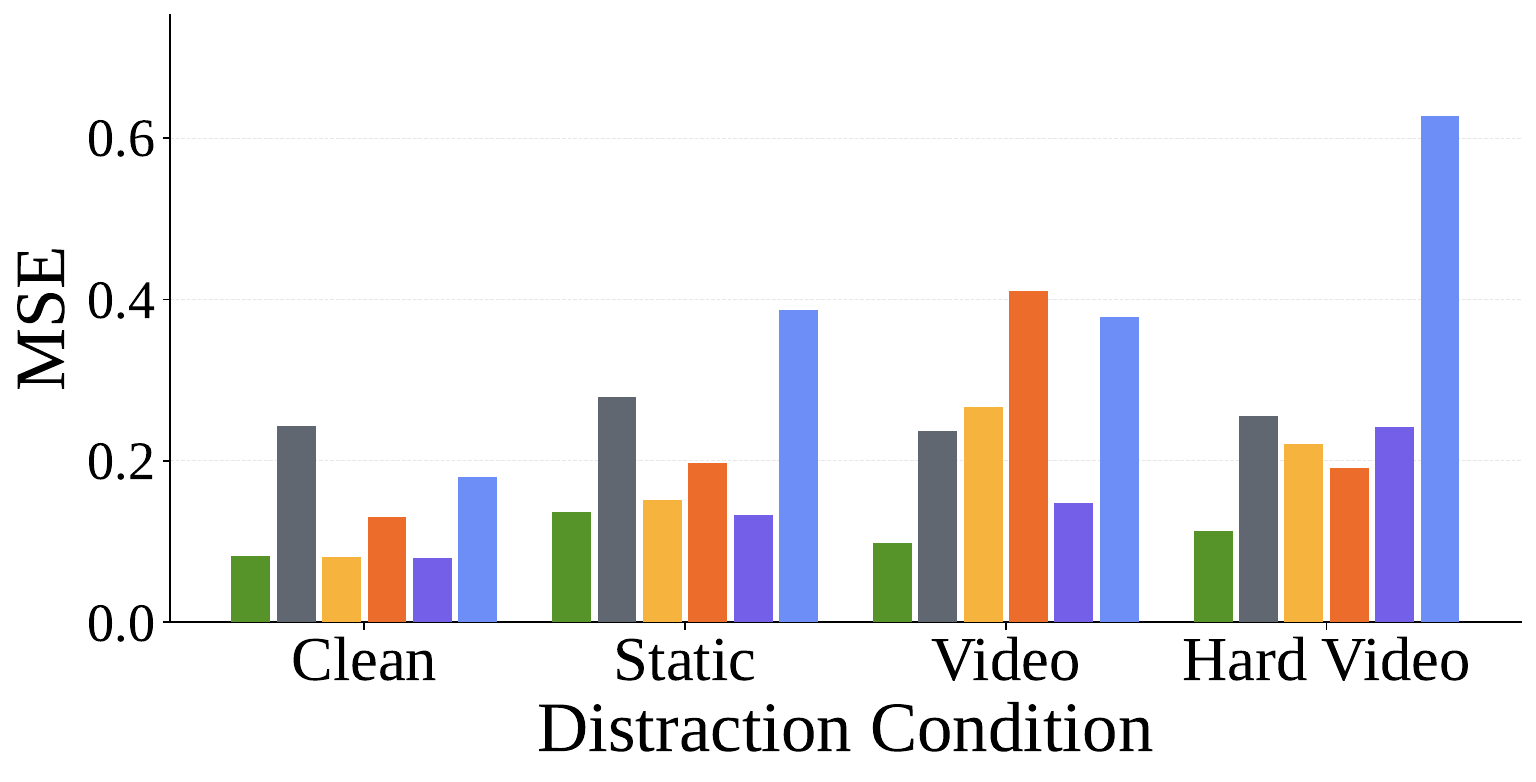}
        \label{fig:linear-probing}
    \end{subfigure}
    \hfill
    \begin{subfigure}[t]{0.47\linewidth}
        \centering
        \caption{Exogenous-variance ratio under matched video distractions.}
        \includegraphics[width=\linewidth]{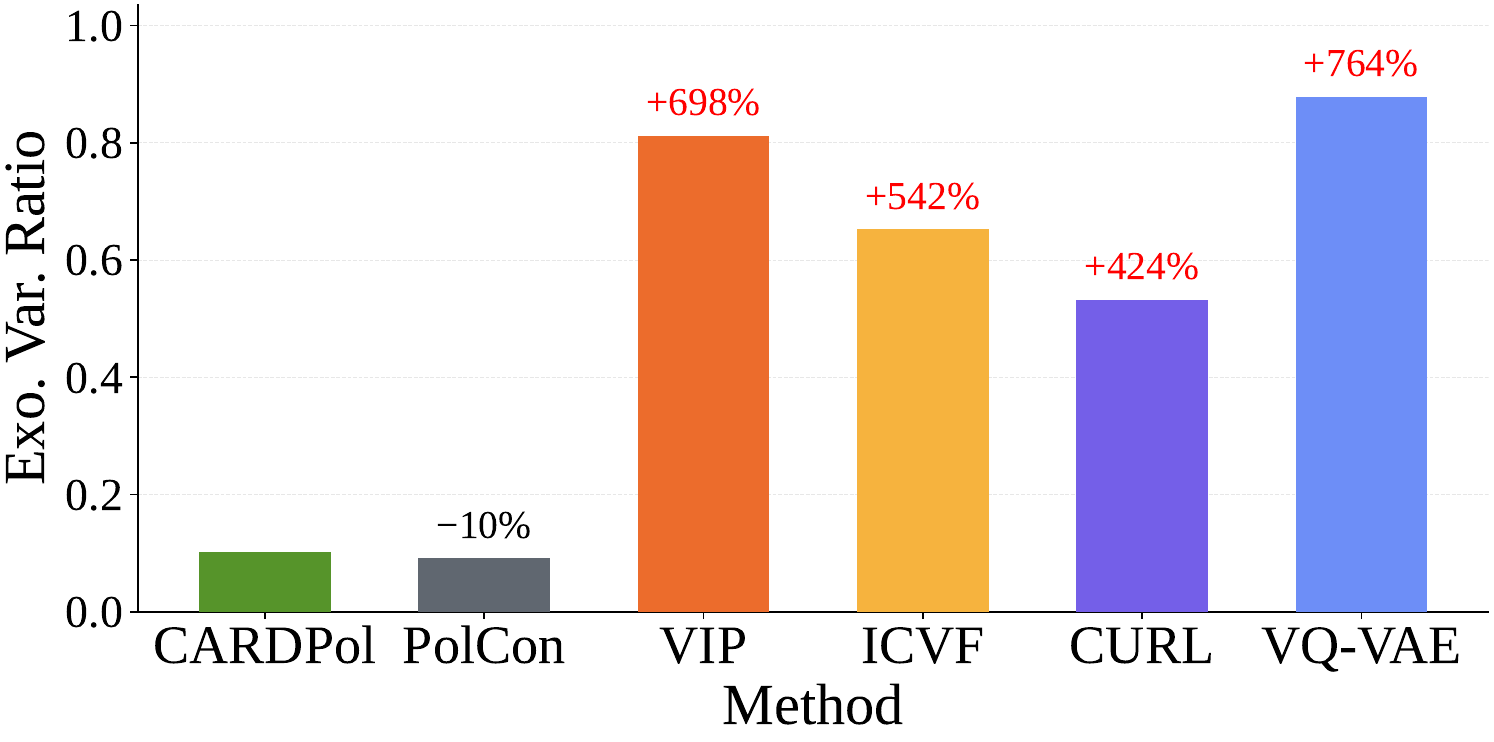}
        \label{fig:exo-variance}
    \end{subfigure}
    \vspace{-0.3em}
    % Second row: shared legend
    \includegraphics[width=0.65\linewidth]{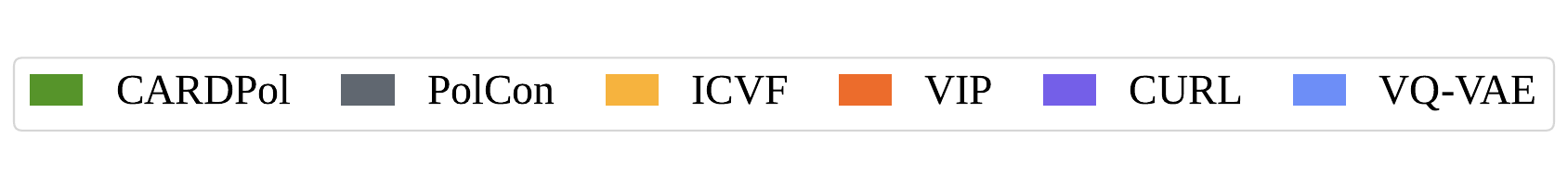}
    \caption{Endogenous-state decoding and sensitivity to exogenous distractions in DMC. Percentages indicate changes relative to \method.}
    \label{fig:endo-exo-bar-charts}
\end{figure}
% To this point, we have provided evidence that \method does capture control-relevant information better than related methods. We next evaluate how strongly the representations change when exogenous visual content varies while the endogenous trajectory is held fixed.
Accurate state decoding does not establish invariance to distractions. A representation may retain both endogenous and exogenous information. We therefore measure representation changes across visual distractors while holding the endogenous trajectory fixed.

\paragraph{Experimental Methodology.}
We use matched trajectories in which the same endogenous state sequence is rendered under multiple video distractors. Let $\tilde{z}_{d,t}$ denote the standardized embedding at timestep $t$ under distractor $d$, where each embedding dimension is standardized over all distractors and timesteps. We measure the ratio of distractor-induced variance to within-trajectory temporal variance as
\begin{equation}
\mathrm{ExoVarRatio}
=
\frac{
    \frac{1}{T}\sum_{t=1}^{T}
    \operatorname{Tr}\!\left(
        \operatorname{Cov}_{d}[\tilde{z}_{d,t}]
    \right)
}{
    \frac{1}{D}\sum_{d=1}^{D}
    \operatorname{Tr}\!\left(
        \operatorname{Cov}_{t}[\tilde{z}_{d,t}]
    \right)
}.
\label{eq:exo_variance}
\end{equation}
The numerator measures representation variance across distractors while holding the endogenous state fixed, while the denominator measures the overall temporal variance of the representation along the trajectory. A lower ratio indicates less variation across distractors relative to temporal variation within trajectories. Because the numerator and denominator measure different sources of variation, this ratio is not necessarily bounded by one. Additional details are provided in \Cref{app:matched_distractors}

% Thus, a lower value indicates that a smaller fraction of the representation's variation is attributable to the exogenous distractor. Additional details are provided in \todo{}

% \paragraph{Experimental Methodology.} Given a fixed endogenous state trajectory in DMC \(\{s_t\}_{t=0}^T\), we render each state \(s_t\) with \(N\) exogenous distractor states \(\{e_t^i\}_{i=1}^N\), producing observations \(x_t^i = x(s_t, e_t^i)\). We then embed each observation as \(z_t^i = \phi_\theta(x_t^i)\). For each method, we normalize the embeddings to have zero mean and unit variance so there isn't a mismatch between representation scales. For each timestep \(t\), we compute the covariance of the embeddings across distractors (\cref{eq:embedding_covariance}), and define the sensitivity of the representation to distractions by averaging the total embedding variance across timesteps (\cref{eq:variance_measure}):\\
% \begin{subequations}
% \begin{minipage}{0.49\linewidth}
% \begin{equation}
% \Sigma_t^\phi
% =
% \operatorname{Cov}_{i \in \{1,\dots,N\}}
% \left[
% \phi_\theta(x_t^i)
% \right]
% \label{eq:embedding_covariance}
% \end{equation}
% \end{minipage}
% \hfill
% \begin{minipage}{0.49\linewidth}
% \begin{equation}
% V^\phi
% =
% \frac{1}{T+1}
% \sum_{t=0}^T
% \operatorname{Tr}\left(\Sigma_t^\phi\right)
% \label{eq:variance_measure}
% \end{equation}
% \end{minipage}
% \end{subequations}\\
% A value of $V^\phi = 0$ would indicate invariance to the sampled distractor changes along this fixed endogenous trajectory.

\paragraph{Results.} In \Cref{fig:exo-variance}, we plot the variance defined in \cref{eq:exo_variance}, aggregated across the \texttt{Hard} datasets for Cheetah and Walker. 
% \method (in green) achieves the lowest variance ($V^\method\approx 0.1$) compared to the next best baseline ($V^\text{CURL}\approx0.5$). This helps establish that \method embeddings are least sensitive to the sampled exogenous video distractors.
\Cref{fig:exo-variance} shows that \method and PolCon have substantially lower exogenous-variance ratios than the other evaluated methods, with PolCon achieving a slightly lower ratio than \method. However, \method yields lower state-decoding error than PolCon in every distraction condition (\cref{fig:linear-probing}) and higher downstream returns (\cref{tab:dmc_drqbc_downstream_rl_shift}). Together, these results show the importance of evaluating distractor sensitivity alongside retention of control-relevant information.
To assess sensitivity to the dimensional bottleneck, we vary the embedding dimension from 8 to 2048 in \Cref{sec:bottleneck_ablation} and show that \method maintains the lowest exogenous-variance ratio and state-decoding error throughout this range among the tested methods, suggesting that its advantage is not confined to the default representation size.

\subsubsection{Goal-Similarity Analysis with VIP and CARDPol}
Finally, we test whether \method can reduce distractor sensitivity when added to an existing representation-learning objective.
\label{sec:vip-auxiliary}
\begin{figure}[t]
    \centering
    \begin{subfigure}[t]{0.3\linewidth}
        \centering
        \caption{Changes in goal similarity due to only robot movement.}
        \includegraphics[width=\linewidth]{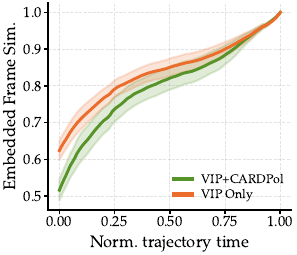}
        \label{fig:vip-static-distractor}
    \end{subfigure}
    \hfill
    \begin{subfigure}[t]{0.3\linewidth}
        \centering
        \caption{Changes in goal similarity due to only exogenous movement.}
        \includegraphics[width=\linewidth]{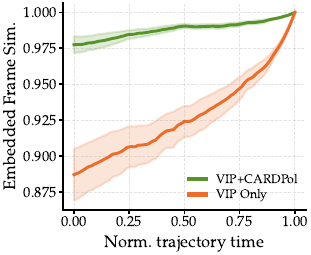}
        \label{fig:vip-static-robot}
    \end{subfigure}
    \hfill
    \begin{subfigure}[t]{0.3\linewidth}
        \centering
        \caption{Mean squared error from decoding representations to human pose on EgoDex dataset.}
        \includegraphics[width=\linewidth]{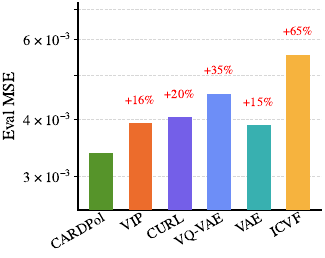}
        \label{fig:egodex-main}
    \end{subfigure}
    \caption{Goal-similarity responses to robot motion (\cref{fig:vip-static-distractor}) and distractor motion (\cref{fig:vip-static-robot}), and human-pose decoding error on EgoDex (\cref{fig:egodex-main}). Percentages indicate changes relative to \method.}
    \label{fig:vip-cardpol-egodex}
    \vspace{-1em}
\end{figure}
\paragraph{Experimental Methodology.} \method can be combined with existing representation-learning methods to encourage invariance to exogenous noise. To demonstrate this, we train two VIP encoders on the same distracted LIBERO dataset: one with the standard VIP objective and one with \method added as an auxiliary loss. Again, VIP is an action-free representation-learning method that learns an embedding space in which cosine similarity is correlated with temporal distance. Training settings and controlled evaluation procedures are provided in \Cref{app:vip_cardpol_analysis}.
\paragraph{Dataset.} We use the LIBERO-Spatial dataset, but each trajectory is rendered with dynamic visual distractions, and the resulting distracted, action-free trajectories are used for encoder training. Since \method requires policy labels, we use the language task label of each trajectory as a proxy for its policy class. 

\paragraph{Results.} In \Cref{fig:vip-cardpol-egodex}, we plot the cosine similarity between each observation embedding and the embedding of the goal image, aggregated over $10$ tasks with $5$ trajectories per task. Both panels use encoders trained on the same distracted LIBERO data, but modify the evaluation trajectories to isolate different sources of visual change. In \cref{fig:vip-static-distractor}, we hold the distractor region fixed while the original demonstration evolves. VIP with (green) and without (orange) the \method auxiliary loss produces similar goal-similarity curves, suggesting that adding \method does not interfere with VIP's ability to represent task-relevant robot motion. In \cref{fig:vip-static-robot}, we instead keep the robot static while allowing only the distraction to move. Standard VIP assigns importance to the dynamic but task-irrelevant visual features, causing the predicted goal-similarity to change throughout the trajectory. In contrast, VIP trained with \method as an auxiliary loss produces a largely unchanged goal-similarity estimate, indicating reduced sensitivity of the goal-similarity readout to the exogenous distraction.
\section{Limitations and Conclusion}
% In this work, we present a method for extracting endogenous representations from action-free trajectories in Exogenous Block MDPs.
% Our results provide evidence that policy identity can serve as useful supervision for learning representations that retain endogenous state information while reducing sensitivity to exogenous visual variation, without requiring action labels.
% Policy identity therefore provides an alternative source of supervision for learning control-relevant representations when action labels are unavailable.
% We demonstrated the efficacy of \method with a series of experiments in the Distracting Control Suite~\citep{stone2021distracting}, OGBench~\citep{ogbench_park2025}, and the LIBERO~\citep{liu2023liberobenchmarkingknowledgetransfer} benchmark. 
Our results show that policy identity provides useful supervision for action-free representation learning, and that the way this supervision is used matters. \method improves downstream control over the evaluated policy-contrastive baseline, preserves decodable endogenous information, and exhibits reduced sensitivity to visual distractions. Its applications to joint behavior cloning, human video, and VIP pretraining demonstrate its use across different training settings.  \method requires informative trajectory partitions and can exploit visual shortcuts when exogenous context correlates with policy identity. Task annotations provide useful empirical supervision in our LIBERO and EgoDex experiments, but need not satisfy the theoretical assumptions. Our human-video evidence concerns pose decodability from annotated recordings. Robustness to policy-correlated visual context and methods for correcting such correlations remain untested.
% The method relies on behavioral differences providing informative supervision about endogenous dynamics. Its effectiveness can be undermined when behavior policies depend on exogenous information or when exogenous visual context correlates with policy identity in the collected dataset. In these cases, policy classification may exploit distracting features.

\section{AI Use statement}
We used AI tools to assist with manuscript organization and plot styling. The authors reviewed the resulting suggestions and verified quantitative statements against the experimental outputs. The code used to run the experiments, analyze the results, and for baselines was all written without usage of AI. The ideation, math, and theory for this project was also done without the usage of AI tools. 
% \section{Ethics statement}
% In this paper we introduce a novel objective for training representations from realistic data. The work has applications to robotics and learning from human data. Broadly, these fields can have both positive and negative impacts on society, but our method does not directly connect to one particular
% downstream externality.
% \section{Reproducibility}
% We include code with our submission for full transparency. We describe all theoretical assumptions required to re-derive the theory presented in this paper. We include all non-obvious hyperparameters in the appendix required to reproduce our experiments. 

% \clearpage
\bibliography{main}
\bibliographystyle{iclr2027_conference}
% \clearpage
\appendix
\crefalias{subsection}{appendix}
\crefalias{subsubsection}{appendix}
\raggedbottom
\setlength{\intextsep}{8pt plus 2pt minus 2pt}

\section{Experimental Setup} \label{sec:experimental_setup}
In this section, we discuss experimental setups for DMC, LIBERO, and EgoDex as well as formally introduce the Policy-Contrastive Baseline, PolCon.
\begin{figure}[H]
    \centering
    \begin{subfigure}[t]{0.48\linewidth}
        \centering
        \includegraphics[width=\linewidth]{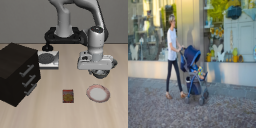}
        \caption{LIBERO Environment}
        \label{fig:libero}
    \end{subfigure}
    \hfill
    \begin{subfigure}[t]{0.48\linewidth}
        \centering
        \begin{subfigure}[t]{0.48\linewidth}
            \centering
            \includegraphics[width=\linewidth]{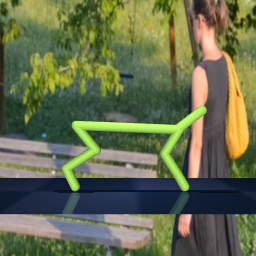}
            \caption{Distracting Control Suite Cheetah}
            \label{fig:cheetah}
        \end{subfigure}
        \hfill
        \begin{subfigure}[t]{0.48\linewidth}
            \centering
            \includegraphics[width=\linewidth]{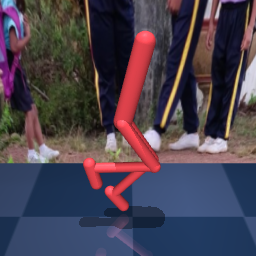}
            \caption{Distracting Control Suite Walker}
            \label{fig:walker}
        \end{subfigure}
        \label{fig:dcs}
    \end{subfigure}
    \vspace{0.75em}
    \begin{subfigure}[t]{0.48\linewidth}
        \centering
        \includegraphics[width=\linewidth]{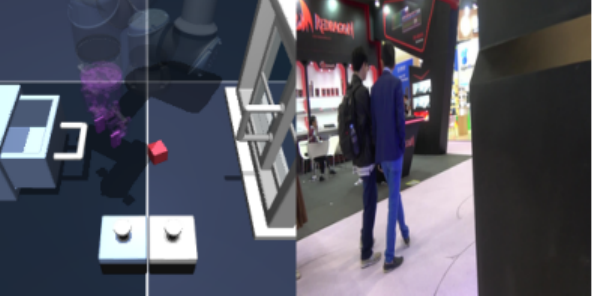}
        \caption{OGBench Scene Environment}
        \label{fig:ogbench-scene}
    \end{subfigure}
    \hfill
     \begin{subfigure}[t]{0.48\linewidth}
        \centering
        \includegraphics[width=\linewidth]{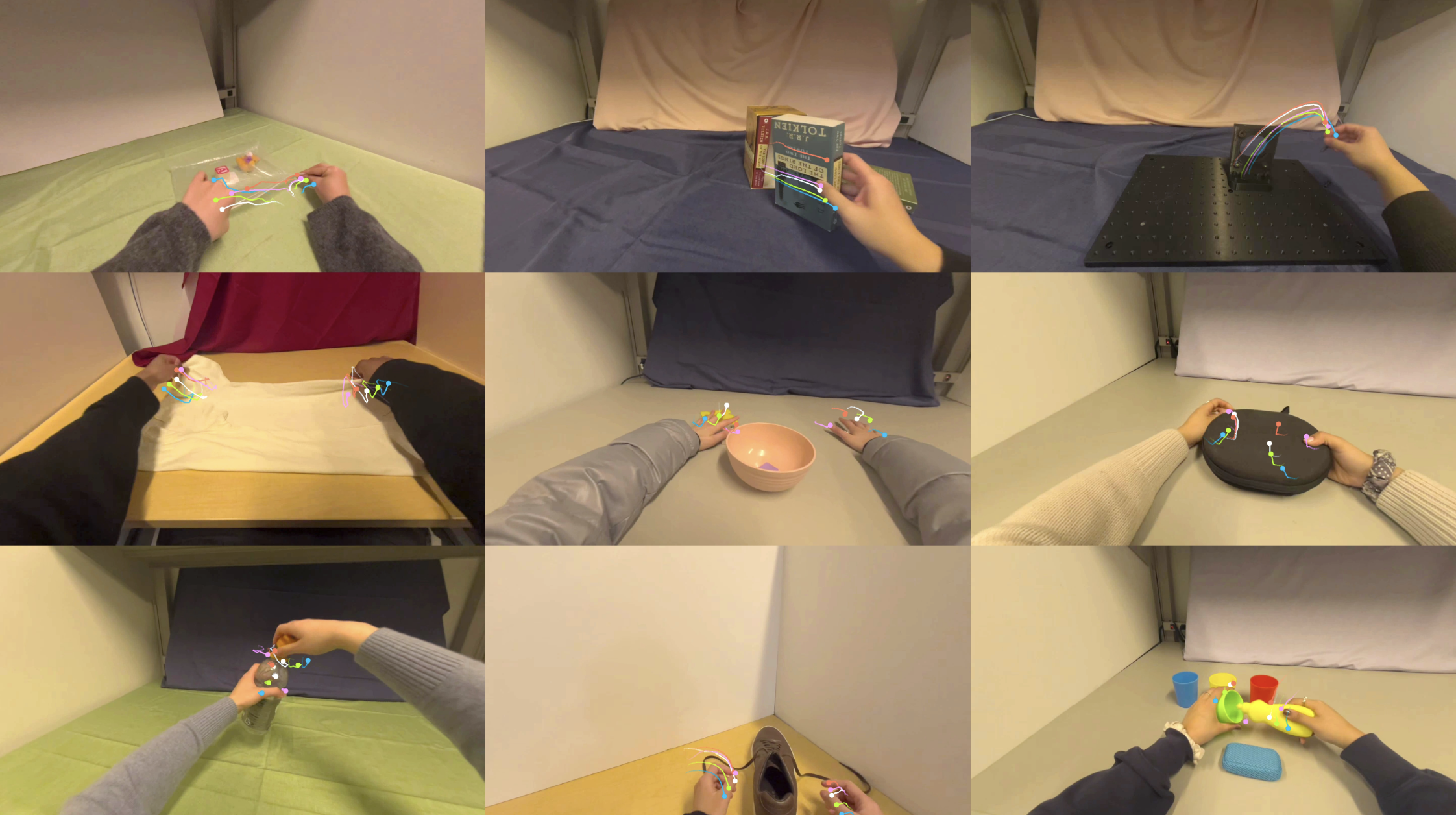}
        \caption{EgoDex Data}
        \label{fig:ogbench-cube}
     \end{subfigure}
    \caption{Visualization of distracted environments.}
    \label{fig:environments}
\end{figure}
\subsection{DeepMind Control Suite}
\label{sec:dmc_data}
\paragraph{Trajectory collection.}
We collect trajectories in the Cheetah-run and Walker-walk tasks using state-based SAC policies saved at different stages of training. Each checkpoint contributes 250k transitions. \Cref{tab:dmc_dataset_return_stats} reports checkpoint performance and identifies the subsets used to construct the three-, five-, and seven-policy datasets, containing 750k, 1.25M, and 1.75M transitions, respectively. The five-policy configuration is used for the main results. Checkpoint identity provides the policy label for \method; actions and rewards are withheld during representation pretraining. Downstream offline RL uses 250k expert transitions with action and reward labels. These transitions are the expert trajectories also included in pretraining.

\begin{table}[ht!]
\centering
\caption{Checkpoint returns and membership in the three-, five-, and seven-policy pretraining datasets. Bullets indicate included checkpoints.}
\label{tab:dmc_dataset_return_stats}
\small
\setlength{\tabcolsep}{4pt}
\begin{tabular}{c|cccc|cccc}
\toprule
 & \multicolumn{4}{c|}{Cheetah Run} & \multicolumn{4}{c}{Walker Walk} \\
Checkpoint & Return & 3 & 5 & 7 & Return & 3 & 5 & 7 \\
\midrule
1 & 4{\scriptsize$\pm$1} &  & $\bullet$ & $\bullet$ & 30{\scriptsize$\pm$5} &  & $\bullet$ & $\bullet$ \\
2 & 195{\scriptsize$\pm$72} &  & $\bullet$ & $\bullet$ & 409{\scriptsize$\pm$95} &  & $\bullet$ & $\bullet$ \\
3 & 542{\scriptsize$\pm$19} & $\bullet$ & $\bullet$ & $\bullet$ & 733{\scriptsize$\pm$30} &  &  & $\bullet$ \\
4 & 577{\scriptsize$\pm$22} &  &  & $\bullet$ & 810{\scriptsize$\pm$40} & $\bullet$ & $\bullet$ & $\bullet$ \\
5 & 634{\scriptsize$\pm$44} & $\bullet$ & $\bullet$ & $\bullet$ & 838{\scriptsize$\pm$21} &  &  & $\bullet$ \\
6 & 699{\scriptsize$\pm$15} &  &  & $\bullet$ & 885{\scriptsize$\pm$58} & $\bullet$ & $\bullet$ & $\bullet$ \\
7 & 804{\scriptsize$\pm$16}$^\dagger$ & $\bullet$ & $\bullet$ & $\bullet$ & 968{\scriptsize$\pm$12}$^\dagger$ & $\bullet$ & $\bullet$ & $\bullet$ \\
\bottomrule
\end{tabular}
\end{table}

\begin{figure}[H]
\captionsetup{skip=4pt}
\centering
\begin{minipage}[b]{0.99\textwidth}
    \centering
    \includegraphics[width=\textwidth]{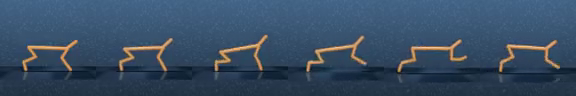}
    \caption*{(a) \texttt{Clean} Environment}
\end{minipage}
\hfill
\begin{minipage}[b]{0.99\textwidth}
    \centering
    \includegraphics[width=\textwidth]{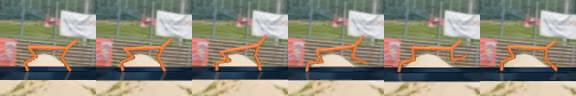}
    \caption*{(b) \texttt{Static}: the background remains fixed within each episode.}
\end{minipage}
\begin{minipage}[b]{0.99\textwidth}
    \centering
    \includegraphics[width=\textwidth]{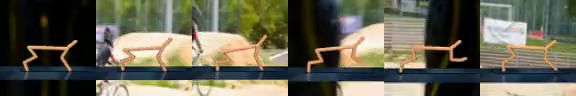}
    \caption*{(c) \texttt{video}: the background changes throughout the episode. The \texttt{video} setting uses a subset of the videos in the DAVIS~\citep{ponttuset20182017davischallengevideo} dataset as background distractions.}
\end{minipage}
\caption{Example visual observations in the Cheetah domain}
\label{fig:dcs-visualization}
\end{figure}

\paragraph{Visual observations and distractions.}
Observations are rendered as 84$\times$84 RGB images and processed into stacks of three consecutive frames, with an action repeat of two. We evaluate four visual conditions: Clean uses the nominal environment rendering; Static samples a background image and holds it fixed throughout an episode; Video plays a sampled background video; and Hard-video plays a sampled background video from a larger candidate set. Backgrounds are drawn from the Easy and Hard DAVIS partitions described by \citet{stone2021distracting}. Distractors are sampled uniformly and independantly at the start of each episode. Evaluation uses held-out videos defined by \citet{stone2021distracting}. See examples in \Cref{fig:dcs-visualization}.

\subsection{Libero}
\label{sec:libero_data}
We use the LIBERO-Spatial, LIBERO-Object, and LIBERO-Goal suites, each containing ten manipulation tasks. For each task, we use 50 demonstrations, partitioned into training and validation sets at the trajectory level using a $0.9/0.1$ train/val split. Each target-task policy receives action labels only from that task. The representation objective additionally uses observations from all ten tasks, including the target task, with task identity serving as the policy-class label for \method. Mixed-task batches are sampled uniformly across tasks.

We use agent-view RGB observations, resized to $128\times 128 pixels$. The Clean condition uses the original observation. In the Video condition, an EPIC-KITCHENS clip is horizontally concatenated with the agent-view image (making the observation $128 \times 256$), after appropriate resizing. Clips are sampled from the \texttt{P01} partition independently of task identity. Training and evaluation distractors both use \texttt{P01} videos. The policy receives no additional information.

\subsection{EgoDex}
\label{sec:egodex_data}
We use all the trajectories from EgoDex training dataset, covering 111 task classes. Task annotations define the policy classes used by \method. The encoder-pretraining partition uses 334k trajectories, and the separate pose-decoder training partition contains 3.2k. Partitions are constructed using EgoDex's own \texttt{train} and \texttt{test} groups. Pose labels are withheld during encoder pretraining. After freezing the encoder, we train the pose decoder on the separate labeled partition and evaluate it on all the encoder-pretraining observations. \textbf{Their pose labels are used only for evaluation.} The decoder predicts 3D wrist positions in the camera frame, which is included in the dataset.

\subsection{DMC Hyperparameters}
Tables~\ref{tab:dmc_drqbc_hparams} and \ref{tab:dmc_pretrain_hparams} report downstream RL and representation-pretraining settings, respectively.

\begin{table}[H]
\centering
\caption{Downstream offline RL (DrQ+BC) hyperparameters, shared by every pretrained encoder.}
\label{tab:dmc_drqbc_hparams}
\small
\begin{tabular}{p{0.3\linewidth}p{0.62\linewidth}}
\toprule
Hyperparameter & Value \\
\midrule
Algorithm & DrQ+BC (V-D4RL), frozen pretrained encoder \\
Offline dataset & 500 episodes (250k transitions) from one policy \\
Training steps & 500k (1 gradient update every 2 steps) \\
Batch size & 256 \\
Optimizer / learning rate & Adam, $3{\times}10^{-4}$ (actor and critic) \\
Discount $\gamma$ & 0.99 \\
$n$-step return & 3 \\
Critic target update $\tau$ & 0.01 \\
Actor/critic trunk & linear 256 + LayerNorm + tanh \\
Actor/critic MLP & 2 hidden layers of 1024, twin $Q$ \\
Exploration std.\ schedule & linear $1.0 \rightarrow 0.1$ over 250k steps; clip 0.3 \\
BC weight $\alpha$ & 2.5 (TD3+BC normalization $\lambda = \alpha / \overline{|Q|}$) \\
Image augmentation & random shift ($\pm$4 px) \\
Frame stack / action repeat & 3 / 2 \\
Evaluation & every 10k steps, 10 episodes, deterministic policy \\
Reported metric & mean return over the last 5 evaluations; mean $\pm$ s.e.\ over 4 seeds \\
\bottomrule
\end{tabular}
\end{table}

\begin{table}[H]
\centering
\caption{Representation pretraining hyperparameters. Every method uses the same encoder architecture, data, and optimization settings; only the objective differs.}
\label{tab:dmc_pretrain_hparams}
\small
\begin{tabular}{p{0.3\linewidth}p{0.62\linewidth}}
\toprule
Hyperparameter & Value \\
\midrule
\multicolumn{2}{l}{\textit{Shared by all methods}} \\
Encoder & DrQ CNN: 4 conv layers (32 ch, $3{\times}3$, first stride 2) + linear \\
Representation dim. & 256 \\
Input & 3 stacked RGB frames, $84{\times}84$, scaled to $[-1,1]$ \\
Pretraining data & 5 policies $\times$ 500 episodes (+ 50 val.\ episodes each), no actions or rewards \\
Optimizer & Adam ($\beta{=}(0.9, 0.999)$), weight decay $10^{-4}$ \\
Learning rate & $10^{-4}$ \\
Batch size & 512 \\
Epochs & 4 \\
\midrule
\multicolumn{2}{l}{\textit{Method-specific}} \\
\method{} & policy-ID classifier on pairs of frame-stacks $\le K{=}10$ steps apart; MLP 2${\times}$512; LayerNorm + tanh output \\
VIP & $\gamma{=}0.98$ \\
ICVF & $\gamma{=}0.99$, expectile 0.9, shared encoder \\
CURL & InfoNCE with bilinear similarity; positives = two augmentations of the same frame-stack \\
VQ-VAE & codebook 512 $\times$ 256, 16 latents, commitment 0.25, EMA decay 0.99; CNN decoder \\
AE & CNN decoder, pixel reconstruction \\
\bottomrule
\end{tabular}
\end{table}

\clearpage
\subsection{LIBERO Hyperparameters}
Tables~\ref{tab:shared_hparams} and \ref{tab:method_hparams} report LIBERO training settings and method-specific hyperparameters.

\begin{table}[H]
\centering
\small
\caption{Training settings shared by all methods. Every method uses the same ViLT backbone and training recipe; only the auxiliary objective differs.}
\label{tab:shared_hparams}
\begin{tabular}{ll}
\toprule
Setting & Value \\
\midrule
Backbone & ViLT (embed size 128; spatial token downsampled to 64) \\
Observations & Agent-view RGB, $128 \times 128$ (no proprioception, wrist camera, or language) \\
Suites & LIBERO-Goal, LIBERO-Object, LIBERO-Spatial \\
Tasks / seeds & 10 tasks $\times$ 5 seeds per suite \\
Sequence length & 10 \\
Epochs & 50 \\
Batch size & 64 \\
Optimizer & AdamW ($\beta = (0.9, 0.999)$) \\
Learning rate & $1 \times 10^{-4}$, cosine annealing \\
Weight decay & $1 \times 10^{-4}$ \\
Gradient clipping & 100 \\
Data augmentation & Enabled \\
Train split & 0.9 \\
\bottomrule
\end{tabular}
\end{table}

\begin{table}[H]
\centering
\small
\setlength{\tabcolsep}{3.5pt}
\caption{Method-specific hyperparameters. $\lambda$ is the weight on the auxiliary representation loss ($\mathcal{L} = \mathcal{L}_{\text{BC}} + \lambda \mathcal{L}_{\text{rep}}$). All auxiliary heads take the same 64-dimensional pooled visual representation as input.}
\label{tab:method_hparams}
\begin{tabular}{lcccccc}
\toprule
 & \method & VIP & VAE & VQ-VAE & CURL & ICVF \\
\midrule
Rep.\ loss weight $\lambda$ & 0.01 & 0.001 & 0.001 & 0.001 & 0.001 & 0.001 \\
Embedding / latent dim & 64 & 64 & 64 & 64 & 64 & 64 \\
Inputs per sample & $(o_t, o_{t+k})$ & $(o_0, g, o_t, o_{t+1})$ & $o_t$ & $o_t$ & 2 aug.\ views of $o_t$ & $(s, s', s_+, z)$ \\
% \midrule
% \multicolumn{7}{l}{\textit{Method-specific}} \\
% \midrule
% Future offset $k$ & $[1, 10]$ & -- & -- & -- & -- & -- \\
% Discount $\gamma$ & -- & 0.98 & -- & -- & -- & 0.99 \\
% Temperature $\tau$ & -- & -- & -- & -- & 0.1 & -- \\
% Codebook size & -- & -- & -- & 512 & -- & -- \\
% Commitment cost & -- & -- & -- & 0.25 & -- & -- \\
% KL weight & -- & -- & 1.0 & -- & -- & -- \\
% L1 / L2 emb.\ reg. & -- & 0 / 0 & -- & -- & -- & -- \\
% Expectile & -- & -- & -- & -- & -- & 0.9 \\
% Target EMA rate & -- & -- & -- & -- & -- & 0.005 \\
% Goal sampling & -- & -- & -- & -- & -- & 0.3 / 0.5 / 0.2 \\
% Same-goal prob. & -- & -- & -- & -- & -- & 0.5 \\
\bottomrule
\end{tabular}
\end{table}

\paragraph{Auxiliary-loss weight selection.}
We trained each method with the objective $\mathcal{L} = \mathcal{L}_{\mathrm{BC}} + \lambda \mathcal{L}_{\mathrm{aux}}$.
We selected $\lambda$ using a grid search on the video variant of LIBERO suites. For \method{}, VIP, CURL, and VAE, we swept $\lambda \in \{0.0, 0.001, 0.01, 0.1, 1.0\}$ and included a behavior cloning (BC) control with $\lambda = 0$. 
For each method and candidate weight, we trained six policies for 50  epochs, covering target tasks 0, 1, 2 and three training seeds per task. The BC loss used demonstrations from the target task, while the auxiliary loss used data sampled from all ten tasks in the suite.
We evaluated each final checkpoint on 100 rollouts of its target task and selected the weight with the highest mean success rate across the six runs.

This procedure selected $\lambda = 0.01$ for CARDPol and $\lambda = 0.001$ for VIP, CURL, and VAE. We used these weights for the full ten-task LIBERO-Goal comparison and kept them fixed for the LIBERO-Spatial and LIBERO-Object foreground-video experiments. We extended the weight selection to each baseline class (i.e., value-based, reconstruction-based, and contrastive)

\subsection{Policy-Contrastive Baseline}
\label{sec:policy_contrastive_baselines}

To test whether \method{}'s policy-identification objective can be replaced by a contrastive one that uses the same supervision, we train a policy contrastive baseline that uses exactly the same inputs as \method{}: action- and reward-free trajectories, each labeled only with the index $c \in \{1,\dots,N\}$ of the data-collection policy that generated it. It also share \method{}'s encoder $\phi$, frame-stack input $o_t$ (three stacked RGB frames), pretraining data, image augmentation, and optimization settings (\Cref{tab:dmc_pretrain_hparams}). Only the pretraining loss differs. The loss operates on $\ell_2$-normalized embeddings $z = \phi(o)/\lVert\phi(o)\rVert_2$ with no projection head, uses temperature $\tau = 0.1$, and the unnormalized encoder output $\phi(o)$ is the representation used downstream.

\paragraph{Trajectory-agnostic policy contrastive.}
This baseline treats the policy label as a class and applies the supervised contrastive loss of \citet{khosla2021supervisedcontrastivelearning}. Each batch element is a single frame-stack $o^{i}$ with policy label $c^{i}$, sampled independently of its position in the trajectory. Every other frame-stack in the batch from the same policy is a positive; every frame-stack from a different policy is a negative. For an anchor $i$ with positive set $P(i) = \{p \neq i : c^{p} = c^{i}\}$, the loss is
\begin{equation}
  \mathcal{L}_{\text{agn}}
  = -\frac{1}{|\mathcal{V}|} \sum_{i \in \mathcal{V}} \frac{1}{|P(i)|}
    \sum_{p \in P(i)}
    \log \frac{\exp\!\left(z^{i\top} z^{p} / \tau\right)}
              {\sum_{a \neq i} \exp\!\left(z^{i\top} z^{a} / \tau\right)},
  \label{eq:contrapol_agnostic}
\end{equation}
where $\mathcal{V}$ is the set of anchors with at least one positive in the batch. The objective clusters all observations produced by the same policy, regardless of the trajectory or time step they come from. This method does not explicitly select temporally related positive pairs; its positive set is determined solely by policy identity.
\section{Representation Evaluation Protocols}
\label{app:representation_evaluation}

\subsection{Matched-Distractor Representation Analysis}
\label{app:matched_distractors}

\paragraph{Matched evaluation observations.}
We select $100$ trajectories from the expert datasets in each of Cheetah-run and Walker-walk. For each trajectory, we construct $D=60$ observation sequences with identical endogenous states and different video distractors, using re-rendering saved simulator states. Each sequence contains $T=500$ timesteps. Distractors are sampled from the Hard-Video setting from DAVIS. This construction varies the exogenous visual content while preserving the underlying agent motion.

% \paragraph{Embedding extraction and standardization.}
% We evaluate each frozen encoder using the same image preprocessing and frame-stacking procedure used during representation training. Let $z_{d,t}=\phi_\theta(x_{d,t})$ denote the embedding at timestep $t$ under distractor $d$. For each embedding coordinate, we compute its mean and standard deviation across all distractors and timesteps of each matched trajectory. We use these statistics to standardize the embeddings, handling zero-variance coordinates.

% \paragraph{Metric and aggregation.}
% For each matched trajectory, we compute the mean covariance trace across distractors at fixed timesteps and divide it by the mean covariance trace across timesteps within each distractor sequence, as defined in \Cref{eq:exo_variance} (exact procedure found in \cref{sec:exo-variance-fraction}). We compute the ratio separately for trajectory, then average the value.

% \paragraph{Exogenous Variance Ratio}
% \label{sec:exo-variance-fraction}
% This metric compares representation variation across distractors at a fixed endogenous state with temporal variation within each rendered trajectory. It is a ratio of covariance traces, not a decomposition of total variance, and need not lie between zero and one, using a \textbf{matched distraction dataset}: the same trajectory of $T$ timesteps, replayed under $D \geq 2$ different background distractors, so that for a fixed timestep $t$ the true state is identical across distractor instances $d = 1, \dots, D$, and only the background differs.

\paragraph{Embedding extraction.}
We embed an observation $x_{d,t}$ which denotes the timestep $t$ in the trajectory with distraction $d$:
\begin{equation}
z_{d,t} = \phi_\theta(x_{d,t}) \in \mathbb{R}^{d_z}, \qquad d = 1,\dots,D,\; t = 1,\dots,T.
\end{equation}

\paragraph{Standardization.}
Each embedding dimension is $z$-scored using the mean and standard deviation pooled over all $D \times T$ observations of each matched trajectory.:
\begin{equation}
\tilde{z}_{d,t} = \frac{z_{d,t} - \mu}{\sigma}, \qquad \mu, \sigma \in \mathbb{R}^{d_z} \text{ computed over all } (d,t).
\end{equation}
This puts all dimensions on comparable scale before computing covariance traces, so the result isn't dominated by a few high-magnitude dimensions.

\paragraph{Temporal (total) variance.}
For each distractor instance $d$, we compute the covariance of the embedding across time and take its trace:
\begin{equation}
\mathrm{tr\text{-}cov}_{\text{temporal}}(d) = \operatorname{tr}\big(\operatorname{Cov}_t(\tilde{z}_{d,1},\dots,\tilde{z}_{d,T})\big),
\qquad
\overline{\mathrm{tr\text{-}cov}}_{\text{temporal}} = \frac{1}{D}\sum_{d=1}^D \mathrm{tr\text{-}cov}_{\text{temporal}}(d).
\end{equation}
This captures total representation variance driven by the trajectory unfolding over time (task-relevant dynamics \emph{and} any exogenous drift within a single background).

\paragraph{Exogenous variance.}
For each timestep $t$, holding the true state fixed, we compute the covariance of the embedding \emph{across} the $D$ distractor instances (i.e., across background variation only) and take its trace:
\begin{equation}
\mathrm{tr\text{-}cov}_{\text{exo}}(t) = \operatorname{tr}\big(\operatorname{Cov}_d(\tilde{z}_{1,t},\dots,\tilde{z}_{D,t})\big),
\qquad
\overline{\mathrm{tr\text{-}cov}}_{\text{exo}} = \frac{1}{T}\sum_{t=1}^T \mathrm{tr\text{-}cov}_{\text{exo}}(t).
\end{equation}
Since the true state is held fixed across $d$ at a given $t$, any variance here is attributable purely to nuisance background changes, not to task-relevant state changes.

\paragraph{Exogenous variance fraction.}
The final metric is the ratio of exogenous to total temporal variance:
\begin{equation}
\mathrm{ExoVarRatio} = \frac{\overline{\mathrm{tr\text{-}cov}}_{\text{exo}}}{\overline{\mathrm{tr\text{-}cov}}_{\text{temporal}}}.
\end{equation}
A lower ratio indicates less variation across distractors relative to temporal variation within trajectories. Because temporal variation can also contain exogenous changes, the ratio should be interpreted alongside endogenous-state decoding.
% A lower fraction indicates the encoder's representation is relatively invariant to background/nuisance factors (variance is mostly explained by the true trajectory), whereas a higher fraction indicates the representation is substantially driven by exogenous, task-irrelevant information. 
% This is computed per run --- i.e., independently for each (method, domain, distraction setting, embedding dimension, seed) --- by loading that run's own checkpoint and its corresponding matched-distraction dataset for its domain/distraction setting.

\subsection{VIP with CARDPol: Controlled Goal-Similarity Analysis}
\label{app:vip_cardpol_analysis}

\paragraph{Representation training.}
We train two encoders on the same distracted LIBERO-Spatial
demonstrations: one using the VIP objective and one using
\[
\mathcal{L}
=
\mathcal{L}_{\mathrm{VIP}}
+
\lambda_{\mathrm{aux}}\mathcal{L}_{\method},
\]
where $\lambda_{\mathrm{aux}}=0.1$.
Both conditions use the same ResNet18 encoder, training data, preprocessing, augmentation, and optimization budget. Task identity supplies the policy-class label for \method. No action labels are used.

\paragraph{Controlled evaluation sequences.}
We evaluate five trajectories from each of the ten LIBERO-Spatial tasks. These trajectories are included in representation training. From each trajectory, we construct two evaluation sequences. In the robot-motion condition, the original LIBERO-Spatial demonstration evolves while the added distractor region is held at a fixed video frame. In the distractor-motion condition, the underlying scene is fixed, while the
distractor video evolves.

\paragraph{Goal similarity and aggregation.}
For each evaluation sequence, the goal image is the final frame in the original demonstration. We compute cosine similarity between each observation embedding and the goal embedding:
\[
s_t
=
\frac{
\phi_\theta(x_t)^\top\phi_\theta(x_g)
}{
\|\phi_\theta(x_t)\|_2\,
\|\phi_\theta(x_g)\|_2
}.
\]
We map trajectory timesteps to normalized time in $[0,1]$ because not all demonstrations have the exact same number of frames. Curves are aggregated by averaging within tasks, then across tasks. The shaded regions indicate  confidence interval across trajectories and tasks.

\section{\method Ablations}
\subsection{Sensitivity to $K$}
\label{sec:k_ablation}
\begin{figure}[H]
      \centering
      \includegraphics[width=0.95\linewidth]{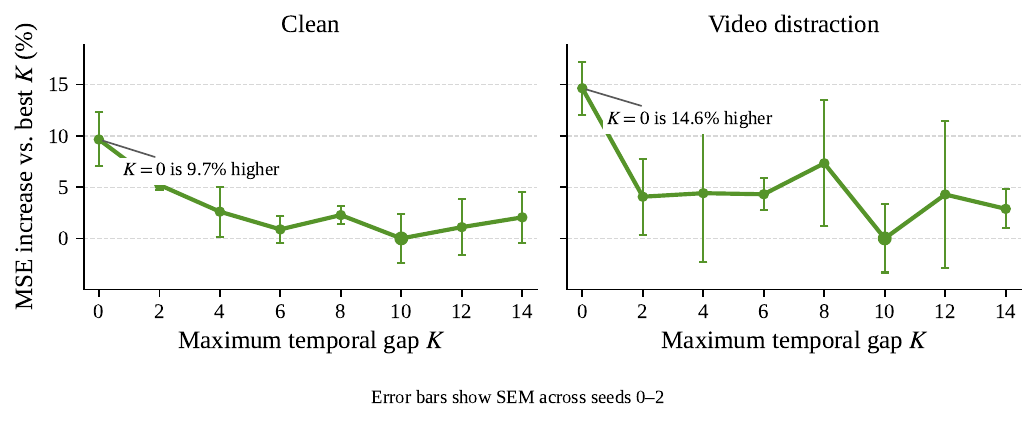}
      \caption{\method{} endogenous-state decoding error as a function of the
      maximum temporal offset \(K\). Each panel shows the percentage increase
      in mean validation MSE relative to its lowest observed mean, at \(K=10\).
      Error bars show \(\pm 1\) standard error across three seeds, scaled by
      the same reference MSE.}
      \label{fig:k-sensitivity}
  \end{figure}

In \Cref{fig:k-sensitivity}, we vary the maximum temporal offset \(K\).  For \(K>0\), we sample the offset \(k\) between two observations uniformly from \(\{1,\ldots,K\}\). At \(K=0\), both encoder inputs receive the same single-frame observation. Among the tested offsets, \(K=10\) yields the lowest mean endogenous-state decoding error in both settings. At \(K=0\), the mean error is 9.7\% higher in the clean setting and 14.6\% higher in the video-distraction setting, relative to \(K=10\).

\clearpage
\subsection{Sensitivity to Representation Dimension}
\label{sec:bottleneck_ablation}
\begin{figure}[H]
    \centering
\includegraphics[width=0.99\linewidth]{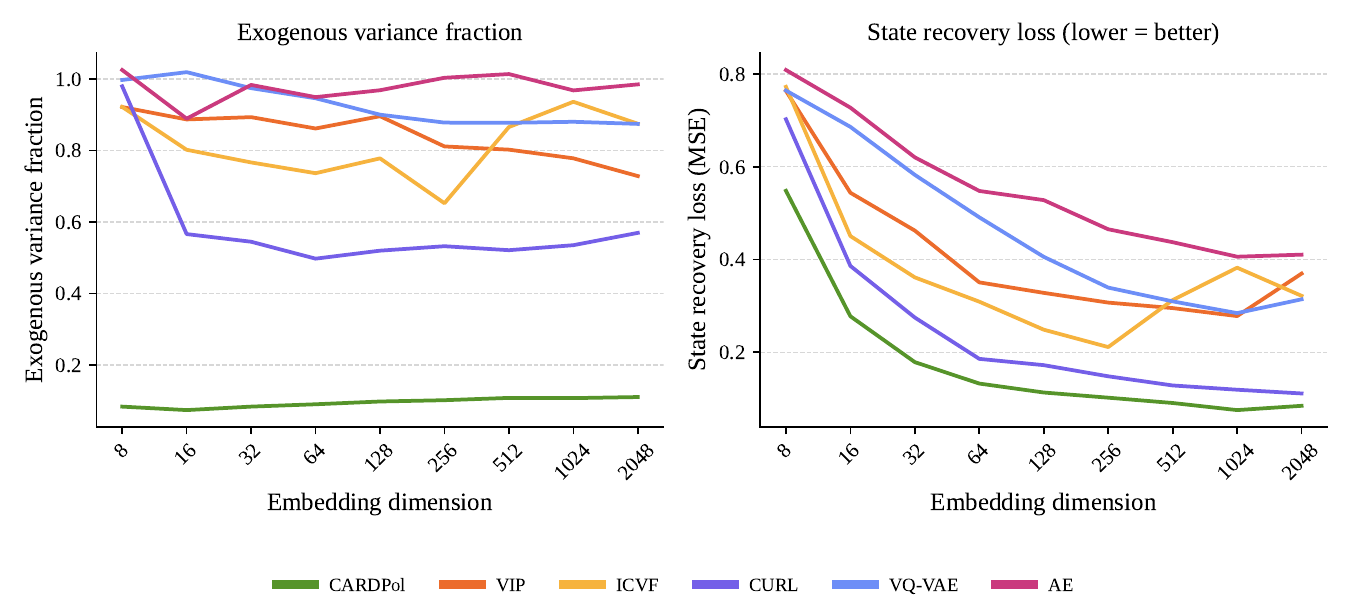}
    \caption{Effect of embedding dimension on exogenous sensitivity (left; lower is better) and endogenous-state decoding (right; lower is better). \method maintains the lowest plotted values across the evaluated dimensions.}
    \label{fig:dimensionality_ablation}
\end{figure}

We evaluate whether the representation quality of \method depends on the chosen embedding dimension. We vary the encoder output dimension over $d\in\{8,16,32,64,128,256,512,1024,2048\}$ and evaluate both endogenous-state decoding and sensitivity to exogenous distractions. For each dimension, we retrain each
representation-learning method on each DMC domain (Cheetah and Walker) across the Clean, Static, and Video distraction settings, then freeze the encoder for evaluation. Results are aggregated across all domains and distraction conditions.
\Cref{fig:dimensionality_ablation} shows that \method achieves the lowest state-decoding error and Exogenous Variance ratio across the evaluated dimensions. Increasing the dimension generally improves state decoding, while \method's exogenous sensitivity remains low. The two measurements are complementary: the decoding results show that the representation retains endogenous information, while the matched-distractor analysis measures its sensitivity to exogenous variation. Together, these results suggest that \method's advantage is not confined to the default embedding dimension of $256$ used in the main DMC experiments.

\subsection{Sensitivity to Dataset Composition}
\label{sec:dataset_ablation}

We evaluate sensitivity to dataset composition by pretraining on trajectories from three, five, or seven policy checkpoints. \Cref{tab:dmc_dataset_return_stats} identifies the checkpoints included in each configuration. Each checkpoint contributes $250$k transitions, yielding pretraining datasetsof $750$k, $1.25$M, and $1.75$M transitions, respectively. The downstream expert dataset and frozen-encoder evaluation protocol remain unchanged. This experiment varies both the number of behavior policies and the amount of pretraining data.

Tables~\ref{tab:dmc_drqbc_downstream_rl_shift},  \ref{tab:dmc_drqbc_downstream_rl_shift_3ckpt}, and \ref{tab:dmc_drqbc_downstream_rl_shift_7ckpt}, show that \method remains effective across these dataset compositions. Expanding from three to seven policies improves its mean downstream return in all evaluated conditions, although the trend is not uniformly monotonic across the intermediate five-policy configuration. For example, Cheetah Hard-video achieves returns of 204, 293, and 276 with three, five, and seven policies, respectively. These results suggest that broader pretraining datasets can benefit downstream control, while the particular policy mixture also matters. Because policy count and dataset size vary together, this experiment does not isolate the contribution of behavioral diversity.

% Generated by scripts/make_tables.py on 2026-09-25T15:49:55.432619-05:00
% Source: drq_shift_aug_summary.csv
\begin{table*}[h!]
\centering
\small
\setlength{\tabcolsep}{5pt}
\renewcommand{\arraystretch}{1.15}
\caption{Downstream DMC returns with encoders pretrained on three policies (750k transitions).}
\begin{tabular}{llcccccc}
\toprule
\textbf{Env.} & \textbf{Exo.} & \textbf{\method{}} & \textbf{VIP} & \textbf{ICVF} & \textbf{VAE} & \textbf{VQVAE} & \textbf{CURL} \\
\midrule
\multirow{4}{*}{\textsc{Cheetah}}
& Clean & $\mathbf{518 \pm 20}$ & $374 \pm 31$ & $437 \pm 16$ & $211 \pm 11$ & $123 \pm 10$ & $480 \pm 14$ \\
& Static & $\mathbf{559 \pm 9}$ & $300 \pm 24$ & $464 \pm 17$ & $147 \pm 17$ & $321 \pm 21$ & $\mathbf{565 \pm 7}$ \\
& video & $\mathbf{404 \pm 40}$ & $188 \pm 12$ & $286 \pm 12$ & $128 \pm 8$ & $114 \pm 1$ & $344 \pm 11$ \\
& hard-video & $\mathbf{204 \pm 10}$ & $143 \pm 5$ & $106 \pm 7$ & $100 \pm 3$ & $84 \pm 4$ & $142 \pm 7$ \\
\midrule
\multirow{4}{*}{\textsc{Walker}}
& Clean & $\mathbf{921 \pm 8}$ & $196 \pm 7$ & $746 \pm 12$ & $181 \pm 7$ & $127 \pm 9$ & $687 \pm 53$ \\
& Static & $\mathbf{696 \pm 27}$ & $104 \pm 3$ & $114 \pm 13$ & $64 \pm 1$ & $71 \pm 2$ & $108 \pm 9$ \\
& video & $\mathbf{576 \pm 34}$ & $115 \pm 5$ & $100 \pm 5$ & $103 \pm 4$ & $114 \pm 2$ & $91 \pm 4$ \\
& hard-video & $\mathbf{348 \pm 9}$ & $86 \pm 6$ & $123 \pm 4$ & $67 \pm 1$ & $77 \pm 2$ & $70 \pm 3$ \\
\midrule
% & Mean & $\mathbf{528}$ & $188$ & $297$ & $125$ & $129$ & $311$ \\
\end{tabular}
\label{tab:dmc_drqbc_downstream_rl_shift_3ckpt}
\end{table*}

% Generated by scripts/make_tables.py on 2026-09-26T01:26:52.406095-05:00
% Source: drq_shift_aug_summary.csv
\begin{table*}[h!]
\centering
\small
\setlength{\tabcolsep}{5pt}
\renewcommand{\arraystretch}{1.15}
\caption{Downstream DMC returns with encoders pretrained on seven policies (1.75M transitions).}
\begin{tabular}{llcccccc}
\toprule
\textbf{Env.} & \textbf{Exo.} & \textbf{\method{}} & \textbf{VIP} & \textbf{ICVF} & \textbf{VAE} & \textbf{VQVAE} & \textbf{CURL} \\
\midrule
\multirow{4}{*}{\textsc{Cheetah}}
& Clean & $\mathbf{553 \pm 9}$ & $440 \pm 14$ & $\mathbf{553 \pm 3}$ & $203 \pm 14$ & $128 \pm 6$ & $506 \pm 19$ \\
& Static & $\mathbf{616 \pm 12}$ & $436 \pm 15$ & $559 \pm 11$ & $206 \pm 14$ & $256 \pm 12$ & $518 \pm 23$ \\
& video & $\mathbf{499 \pm 19}$ & $212 \pm 14$ & $368 \pm 5$ & $115 \pm 5$ & $94 \pm 2$ & $374 \pm 10$ \\
& hard-video & $\mathbf{276 \pm 10}$ & $121 \pm 6$ & $231 \pm 15$ & $94 \pm 5$ & $83 \pm 5$ & $176 \pm 5$ \\
\midrule
\multirow{4}{*}{\textsc{Walker}}
& Clean & $\mathbf{933 \pm 4}$ & $372 \pm 23$ & $\mathbf{919 \pm 11}$ & $221 \pm 6$ & $110 \pm 12$ & $767 \pm 16$ \\
& Static & $\mathbf{833 \pm 19}$ & $130 \pm 5$ & $386 \pm 50$ & $66 \pm 2$ & $65 \pm 2$ & $154 \pm 15$ \\
& video & $\mathbf{733 \pm 10}$ & $96 \pm 3$ & $140 \pm 9$ & $86 \pm 2$ & $89 \pm 4$ & $101 \pm 9$ \\
& hard-video & $\mathbf{532 \pm 6}$ & $76 \pm 3$ & $150 \pm 6$ & $80 \pm 6$ & $62 \pm 2$ & $80 \pm 4$ \\
\midrule
% & Mean & $\mathbf{622}$ & $236$ & $413$ & $134$ & $111$ & $334$ \\
\end{tabular}
\label{tab:dmc_drqbc_downstream_rl_shift_7ckpt}
\end{table*}

\begin{figure}[H]
    \centering    \includegraphics[width=0.99\linewidth]{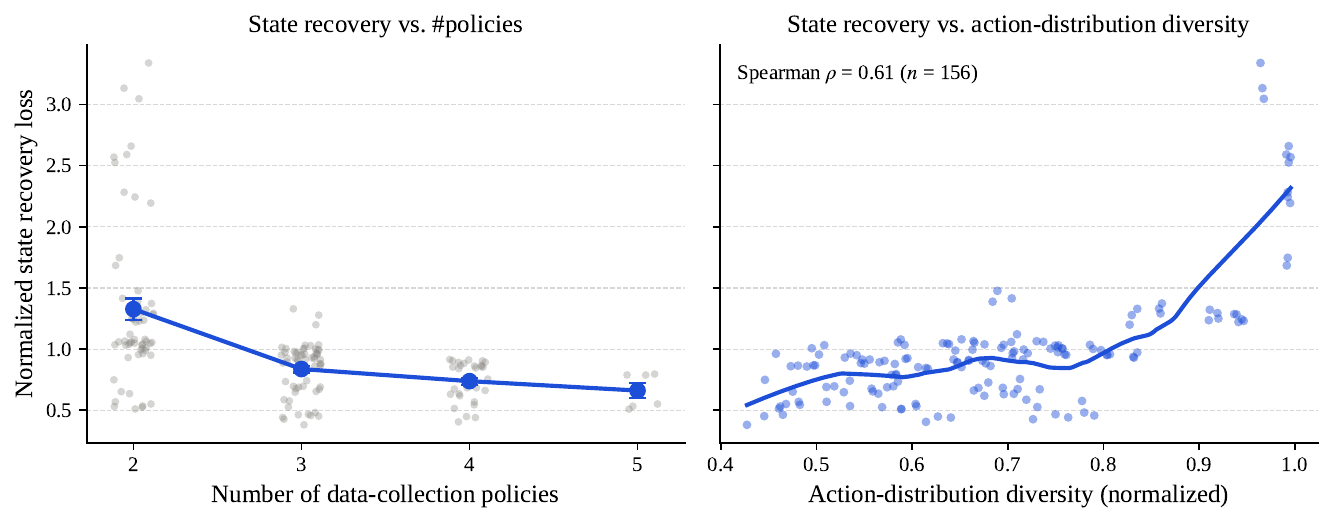}
    \caption{Normalized state-decoding error versus policy count (left) and action-distribution diversity (right). Each included policy contributes 250k transitions. Lower decoding error is better. We quantify action-distribution diversity by fitting a Gaussian kernel density estimate to each policy’s observed actions and classifying held-out actions by their most likely source policy. For a subset of \(m\) policies, we normalize classification accuracy \(A\) as \((A-1/m)/(1-1/m)\), mapping chance accuracy to zero and perfect classification to one. Higher scores indicate more distinguishable marginal action distributions, rather than policy differences conditioned on a shared state.}
    \label{fig:policy_diversity}
\end{figure}

We additionally evaluate state decoding across subsets containing two to five policies in \Cref{fig:policy_diversity}. Each included policy contributes 250k transitions, so policy count and dataset size vary together. Decoding error decreases on average with policy count, whereas higher action-distribution diversity is associated with higher decoding error across the evaluated subsets. This is likely due to the fact that if the endogenous state distributions are highly distinguishable (as would be the case random vs expert data), it becomes extremely easy to classify transitions.
\section{Additional Control Experiments}
% \subsection{LIBERO per-task Performance}
% \input{figures/tables/libero_per_task}
\subsection{LIBERO Foreground Distractions}
We evaluated BC, CARDPol, VIP, CURL, and VAE on all ten tasks in each
of LIBERO-Goal, LIBERO-Spatial, and LIBERO-Object. During training and
evaluation, we composited frames from an EPIC-KITCHENS video into the
$128 \times 128$ agent-view RGB observations. A simulator segmentation
mask identified pixels belonging to the floor, walls, and table where
present. We replaced these pixels with video while preserving the
robot, objects, and fixtures. The video advanced by one frame per
observation. 

We trained a separate ViLT-based policy for each target task using
agent-view RGB as its sole input. Policies trained for 50 epochs with
a batch size of 64 and a 90/10 demonstration split. The BC objective
used demonstrations from the target task, and auxiliary objectives
sampled from all ten tasks within the corresponding suite. 

\begin{figure}[H]
  \centering
  \includegraphics[width=\linewidth]{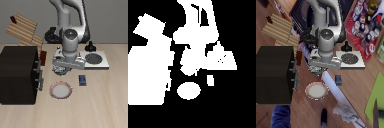}
  \caption{Foreground-video distraction on LIBERO-Goal. From left to
  right, the original agent-view observation, the mask of preserved
  pixels in white, and the composited observation that is used in the foreground background experiments.}
  \label{fig:libero-foreground-distraction}
\end{figure}

We evaluated each final checkpoint on 100 episodes with a horizon
of 600 steps. For each suite, we averaged success over its ten tasks
for each complete training seed. \Cref{tab:libero-foreground-distraction}
reports the mean and standard error of the performance and \Cref{fig:libero-foreground-distraction} shows an example observation.

  \begin{table}[t]
  \centering
  \caption{LIBERO success rates (\%) under foreground-video distraction.
  Each seed score averages success over all ten tasks in the suite.
  Entries report the mean $\pm$ one standard error across 3 seeds}
  \label{tab:libero-foreground-distraction}
  \begin{tabular}{lccc}
  \toprule
  Method & LIBERO-Goal & LIBERO-Spatial & LIBERO-Object \\
  \midrule
  No Rep.      & $57.10 \pm 1.69$ & $\mathbf{53.45 \pm 0.45}$ & $40.25 \pm 0.75$ \\
  \method & $\mathbf{60.87 \pm 0.52}$ & $51.30 \pm 1.82$ & $\mathbf{44.85 \pm 4.95}$ \\
  VIP     & $54.26 \pm 1.98$ & $47.30 \pm 1.80$ & $40.83 \pm 2.06$ \\
  CURL    & $58.04 \pm 1.35$ & $47.73 \pm 1.96$ & $33.43 \pm 0.66$ \\
  VAE     & $56.74 \pm 1.54$ & $50.40 \pm 2.78$ & $40.75 \pm 0.55$ \\
  \bottomrule
  \end{tabular}
  \end{table}

\clearpage
\subsection{Downstream Control in OGBench}
\label{sec:ogbench-results}
We additionally evaluate frozen representations on visual manipulation tasks from OGBench. These experiments extend the DMC evaluation to a different task family and use Implicit Q-Learning (IQL; \citet{iql}) as the downstream offline RL algorithm. We evaluate five tasks in \texttt{visual-cube-single} and the Open Drawer task in \texttt{visual-scene}, under clean and video-distracted observations.

In the OGBench tasks, we construct datasets using the default data generation pipelines from the OGBench code base. Additionally, we add distractions to the environments by concatenating a video to the right of the original observation (see \Cref{fig:ogbench-scene}). Each policy dataset contains 1,000,000 transitions total. For the datasets across all the OGBench domains, we use three policies: \texttt{play}, \texttt{noisy} ($\xi=0.1$), and \texttt{noisy} ($\xi=0.3$), using OGBench's own generation code. Behavior identity supplies the policy label for \method. Representation pretraining uses the three datasets, with actions and rewards withheld. Downstream IQL uses the \texttt{noisy} ($\xi=0.1$) as has shown to be most performant on \texttt{visual-cube} in \citet{ogbench_park2025}. Distracted observations are constructed by concatenating DAVIS dataset videos to the original observation.

\paragraph{Experimental protocol.}
We pretrain each encoder on the observation-only datasets described above, withholding actions and rewards. We then freeze the encoder and train IQL on the \texttt{Noisy} $\xi=0.1$ dataset, using their action and reward labels. All representation methods use the same pretraining data and downstream evaluation protocol. We report results over 12 training seeds. For \texttt{visual-cube-single}, success rates are aggregated across the five evaluation tasks. The table reports final-checkpoint success.

\begin{table*}[h!]
\caption{Evaluation performance of an agent trained with IQL~\citep{iql} using frozen pre-trained visual encoders. Each result represents the mean and standard error over 12 seeds.}
\centering
\small
\setlength{\tabcolsep}{4pt}
\renewcommand{\arraystretch}{1.15}
\begin{tabular}{llcccccc}
\toprule
\textbf{Env.} & \textbf{Exo.} & \textbf{\method} & \textbf{VIP} & \textbf{ICVF} & \textbf{AE} & \textbf{VQVAE} & \textbf{CURL} \\
\midrule
\multirow{2}{*}{\shortstack[l]{\textsc{cube}\\(5 tasks)}}
& clean & $\mathbf{0.80 \pm 0.01}$ & $0.59 \pm 0.03$ & $0.16 \pm 0.02$ & $0.71 \pm 0.03$ & $0.00 \pm 0.00$ & $0.41 \pm 0.03$
 \\
& hard-video  & $\mathbf{0.41 \pm 0.02}$ & $0.15 \pm 0.01$ & $0.00 \pm 0.00$ & $0.00 \pm 0.00$ & $0.00 \pm 0.00$ & $0.00 \pm 0.00$
\\
 \midrule
\multirow{2}{*}{\shortstack[l]{\textsc{scene} \\(1 task)}}
& clean & $\mathbf{0.29 \pm 0.03}$ & $0.02 \pm 0.01$ & $0.03 \pm 0.01$ & $0.05 \pm 0.02$ & $0.00 \pm 0.00$ & $0.02 \pm 0.01$
 \\
& hard-video & $\mathbf{0.17 \pm 0.02}$ & $0.02 \pm 0.01$ & $0.00 \pm 0.00$ & $0.00 \pm 0.00$ & $0.00 \pm 0.00$ & $0.01 \pm 0.00$
 \\
\bottomrule
\end{tabular}
\label{tab:ogbench-results}
\end{table*}

\paragraph{Results.} \Cref{tab:ogbench-results} reports final-checkpoint success rates. \method achieves the highest mean success rate in both environments and observation conditions. In \texttt{visual-cube-single}, it achieves success rates of $0.80$ with clean observations and $0.41$ with video distractions, compared with $0.71$ and $0.15$ for the strongest respective baselines. On the Open Drawer task in \texttt{visual-scene}, \method achieves $0.29$ and $0.17$, compared with $0.05$ and $0.02$ for the strongest respective baselines. Performance decreases under distractions, but \method retains higher success rates than the evaluated alternatives. These results extend the evidence for useful frozen representations to visual manipulation with IQL.

\clearpage
\section{Theoretical Guarantees}
\label{sec:theory}
In this section, we show that, under certain  assumptions and in the limit of infinite data, the set of encoders $\phi_\theta$ which minimize $\mathcal{L}_{\text{\method}}$ as given in Equation \ref{eq:cardpol_practical} is exactly the set of encoders which provide complete information about the endogenous state $s_t$ given $x_t$.

\subsection{Proof of \Cref{thm:cardpol}}

Suppose that $M$ is an Ex-BMDP that has \textit{connected, aperiodic} latent dynamics, in the sense that: (1) every latent state in $\mathcal{S}$ can be reached from one another (eventually, with nonzero probability, with some sequence of actions) under $\mathcal{T}_s$, and further, (2) the lengths of possible self-loops of any latent state $s \in \mathcal{S}$ have a greatest common denominator of 1. In order to simplify our theoretical analysis, we make several assumptions:

\begin{assumption}
    $|\mathcal{S}|$, $|\mathcal{E}|$, and $|\mathcal{X}|$ are finite, and that the Markov chain induced by $\mathcal{T}_e$ on $\mathcal{E}$ has all positive entries; in other words, that 
\begin{equation}
\forall e, e', \,\,\,\,\,\Pr_{\mathcal{T}_e}(e_{t+1} =e' | e_t = e)  > 0.    
\end{equation}
\label{ass:finiteness}
\end{assumption}

\begin{assumption}
\label{ass:noise_independant}
For the set of policies $\pi_1,...,\pi_N : \mathcal{X} \rightarrow \mathcal{A}$ on $M$ from which our data is collected:
\begin{equation}
        \forall i, x, x'\in \mathcal{X},a\in \mathcal{A}, \,\,\, \phi(x) = \phi(x') \Rightarrow \Pr_{\pi_i}(a_t|x_t =x ) = \Pr_{\pi_i}(a_t|x_t =x'), \label{eq:full_noise_independence}
    \end{equation}
or, in other words, that the policies ``only pay attention to'' the controllable latent states of the observations, and ignore the noise. 
\end{assumption}
\Cref{ass:noise_independant} stems from the ``noise-independent policy'' assumption from \citet{lamb2023guaranteed,misra2024towards,levine2024multistep,islam2023principled}. Additionally, we assume that the policies differ from each other in a meaningful way:
\begin{assumption}
For some constant hyperparameter $K$, we assume that for all $s,s'\in \mathcal{S}$, there exists some $s'' \in \mathcal{S}$, $k \leq K$, such that $s$ and $s'$ are both reachable from $s''$ in exactly $k$ steps, and some pair of policies $\pi_i, \pi_j$,  such that:

\begin{equation}
    \frac{\Pr_{\pi_i}(s_{t+k} = s | s_{t} = s'')}{\Pr_{\pi_i}(s_{t+k} = s' | s_{t} = s'')} \neq  \frac{\Pr_{\pi_j}(s_{t+k} = s | s_{t} = s'')}{\Pr_{\pi_j}(s_{t+k} = s' | s_{t} = s'')}. \label{eq:dynamics_diff_assumption}
\end{equation}
\end{assumption}
However, we also assume that each policy $\pi_i$, in any given state $s$, will take each possible action with  nonzero probability: this assumption ensures coverage, and also ensures that both sides of Equation \ref{eq:dynamics_diff_assumption} are defined.
Because, for each $\pi_i$, actions depend only on the endogenous latent state $s$, the endogenous state transition probabilities \begin{equation}
\Pr_{\pi_i}(s_{t+1}|s_t)\,\, (= \sum_a \Pr_\mathcal{T_s}(s_{t+1} | s_t,a)\cdot\Pr_{\pi_i}(a|s_t))  \label{eq:state_state_mc}
\end{equation} are Markovian. Moreover, this endogenous latent Markov chain is irreducible and aperiodic (by the assumption that each policy will take each possible action with nonzero probability, and the assumption that $\mathcal{T}_s$ is connected and aperiodic). Therefore, the endogenous latent state $s$ converges at a \textit{unique stationary distribution} $\mu^s_i$. Furthermore, because $\mathcal{T}_e$ is a positive Markov chain, $e$ also converges at a unique stationary distribution  $\mu^e$. We assume that data is collected for a sufficiently long time, such that $\mathcal{D}(\pi_i,k)$ represents these stationary distributions. In other words, if $(x_t,x_{t+k})\sim \mathcal{D}(\pi_i,k)$, then 

\begin{equation}
    x_t \sim \mathcal{Q}(s_t,e_t)\text{, where }s_t \sim \mu^s_i\text{ and }e_t \sim \mu^e. \label{eq:stationary_t}
\end{equation}
Furthermore:
\begin{equation}
\begin{split}
    x_{t+k}&\sim \mathcal{Q}(s_{t+k},e_{t+k})\text{, where }\\
    \Pr(s_{t+k}|s_t)& = \sum_{s_{t+1},...,s_{t+k-1}\in \mathcal{S}} \prod_{t'=t}^{t+k-1}\Pr_{\pi_i}(s_{t'+1} | s_{t'})  \text{ and }\\
    \Pr(e_{t+k}|e_t) &= \sum_{e_{t+1},...,e_{t+k-1}\in \mathcal{E}} \prod_{t'=t}^{t+k-1}\Pr_{\mathcal{T}_e}(e_{t'+1} | e_{t'}). \label{eq:stationary_t_plus_k}
\end{split}
\end{equation} 
Note that $\Pr_{\pi_i}(s_{t'+1} | s_{t'})$ in Equation \ref{eq:stationary_t_plus_k} is defined in Equation \ref{eq:state_state_mc}. We see that Equations \ref{eq:stationary_t} and \ref{eq:stationary_t_plus_k} fully describe the distribution $\mathcal{D}(\pi_i,k)$.
%: combining them, we have:
% \begin{equation}
%     \Pr_{\pi_i}(x_t,x_{t+k}) = \mu^s_i(\phi(x_t))
% \end{equation}
% Additionally, assume for some $K$, that for all $s,s'\in \mathcal{S}$, there exists some $x'' \in \mathcal{X}$ and $k \leq K$ such that, for pair of policies $\pi_i, \pi_j$:
% \begin{equation}
%     \frac{\Pr_{\pi_i}(s_{t+k} = s | x_{t} = x'')}{\Pr_{\pi_i}(s_{t+k} = s' | x_{t} = x'')} \neq  \frac{\Pr_{\pi_j}(s_{t+k} = s | x_{t} = x'')}{\Pr_{\pi_j}(s_{t+k} = s' | x_{t} = x'')} \label{eq:dynamics_diff_assumption}
% \end{equation}
Now, recall the \method loss function (Equation \ref{eq:cardpol_practical}):
\begin{equation}
\begin{split}
    &\mathcal{L}_\method(\phi_\theta) :=
    % \min_f \mathop\mathbb{E}_{k \sim \mathcal{U}(\{1,...,K\}) }
    % \mathop\mathbb{E}_{\pi_i \sim \mathcal{U}(\{\pi_1,...,\pi_N\}) }
    \mathop\mathbb{E}_{{k \sim \mathcal{U}(1,K)}\atop{i \sim \mathcal{U}(1,N)}}
    \mathop\mathbb{E}_{(x_t, x_{t+k}) \sim \mathcal{D}(\pi_i,k)}  -\log( f_{i}(\phi_\theta(x_t),\phi_\theta(x_{t+k}) ; k)) . \label{eq:l_cardpol}
\end{split}
\end{equation}

% \begin{equation}
%     \mathcal{L}_\text{Asym}(\phi_\theta) := \min_f \mathop\mathbb{E}_{k \sim \mathcal{U}(\{1,...,K\}) }
%     \mathop\mathbb{E}_{\pi_i \sim \mathcal{U}(\{\pi_1,...,\pi_N\}) }
%     \mathop\mathbb{E}_{(x_t, x_{t+k}) \sim \mathcal{D}_{(\pi,k)}}  -\log( f_{i}(x_t,\phi_\theta(x_{t+k}) ; k)) 
% \end{equation}

% \textbf{Claim (informal):} In the limit of infinite data, under the Case 1 assumption the encoder $\phi$ associated with $M'$ minimizes both  $\mathcal{L}_\text{Asym}$ and $\mathcal{L}_\text{Sym}$, while under the Case 2 assumption, the encoder  $\phi$ associated with $M'$ minimizes   $\mathcal{L}_\text{Asym}$.

% \begin{theorem} \label{thm:cardpol}
%     Under the above assumptions, the ground-truth encoder $\phi$ associated with $M'$ minimizes $\mathcal{L}_\method$. Furthermore, \textit{any} encoder $\phi'$ which minimizes $\mathcal{L}_\method$ is at least as representationally powerful as $\phi$, in the sense that there exists a function $\sigma$ such that $\forall x,\,\,\sigma(\phi'(x)) = \phi(x)$.
% \end{theorem}
Under the above assumptions, we present and prove \Cref{thm:cardpol}.
\cardpoltheorem*
\begin{proof}
    We first show that $\phi$ minimizes $\mathcal{L}_\method$. Note that the cross-entropy loss in Equation \ref{eq:l_cardpol} is minimized by the function $f^*$ defined as:
\begin{equation}
        \forall x_t, x_{t+k} \in \mathcal{X}, k \in [K],\,\,\, f_i^*(\phi_\theta(x_t), \phi_\theta(x_{t+k}); k) :=  \Pr(\pi_i | x_t, x_{t+k}) . \label{eq:sym_optim}
\end{equation}
Furthermore, $\Pr(\pi_i | x_t, x_{t+k})$ is the \textit{unique} minimizer of the cross-entropy loss function, everywhere that the pair $(x_t,x_{t+k})$ is visited with nonzero probability.

 Note that by Equations \ref{eq:full_noise_independence}, \ref{eq:stationary_t}, and \ref{eq:stationary_t_plus_k}, we have:
 \begin{equation*}
 \begin{split}
       \Pr&(\pi_i | x_t, x_{t+k})  = \frac{\Pr_{\pi_i}(x_{t+k}|x_t) \cdot \Pr(\pi_i|x_t)}{\sum_{\pi_j} \frac{1}{N} \Pr_{\pi_j}(x_{t+k}|x_t)}\\
       &=\frac{\Pr_\mathcal{Q}(x_{t+k}|\phi(x_{t+k}),\phi_e(x_{t+k}))\cdot \Pr(\phi_e(x_{t+k})|\phi_e(x_{t})) \cdot \Pr_{\pi_i}(\phi(x_{t+k})|\phi(x_{t}))  \cdot \Pr(\pi_i|x_t)}{\sum_{\pi_j} \frac{1}{N} \Pr_\mathcal{Q}(x_{t+k}|\phi(x_{t+k}),\phi_e(x_{t+k}))\cdot \Pr(\phi_e(x_{t+k})|\phi_e(x_{t})) \cdot \Pr_{\pi_j}(\phi(x_{t+k})|\phi(x_{t})) }\\     
      &= \cancel{\frac{\Pr_\mathcal{Q}(x_{t+k}|\phi(x_{t+k}),\phi_e(x_{t+k}))\cdot \Pr(\phi_e(x_{t+k})|\phi_e(x_{t}))}{\Pr_\mathcal{Q}(x_{t+k}|\phi(x_{t+k}),\phi_e(x_{t+k}))\cdot \Pr(\phi_e(x_{t+k})|\phi_e(x_{t}))}}\frac{ \Pr_{\pi_i}(\phi(x_{t+k})|\phi(x_{t}))  \cdot \Pr(\pi_i|x_t)}{ \sum_{\pi_j} \frac{1}{N} \Pr_{\pi_j}(\phi(x_{t+k})|\phi(x_{t})) }\\
&=\frac{ \Pr_{\pi_i}(\phi(x_{t+k})|\phi(x_{t}))  \cdot \Pr(\pi_i|x_t)}{ \sum_{\pi_j} \frac{1}{N} \Pr_{\pi_j}(\phi(x_{t+k})|\phi(x_{t})) }\\
&=\frac{ \Pr_{\pi_i}(\phi(x_{t+k})|\phi(x_{t})) }{ \sum_{\pi_j} \frac{1}{N} \Pr_{\pi_j}(\phi(x_{t+k})|\phi(x_{t})) }  \cdot \frac{\frac{1}{N}\Pr_{\pi_i}(x_t)}{ \sum_{\pi_j} \frac{1}{N} \Pr_{\pi_j}(x_t)}\\
&=\frac{ \Pr_{\pi_i}(\phi(x_{t+k})|\phi(x_{t})) }{ \sum_{\pi_j} \frac{1}{N} \Pr_{\pi_j}(\phi(x_{t+k})|\phi(x_{t})) }  \cdot \frac{ \Pr_\mathcal{Q}(x_{t}|\phi(x_{t}),\phi_e(x_{t})) \mu^e(\phi_e(x_{t})) \mu^s_i(\phi(x_{t}))} { \sum_{\pi_j} \Pr_\mathcal{Q}(x_{t}|\phi(x_{t}),\phi_e(x_{t})) \mu^e(\phi_e(x_{t})) \mu^s_j(\phi(x_{t}))}\\
&=\frac{ \Pr_{\pi_i}(\phi(x_{t+k})|\phi(x_{t})) }{ \sum_{\pi_j} \frac{1}{N} \Pr_{\pi_j}(\phi(x_{t+k})|\phi(x_{t})) }  \cdot \frac{ \mu^s_i(\phi(x_{t}))} { \sum_{\pi_j} \mu^s_j(\phi(x_{t}))}.\\
 \end{split}
 \end{equation*}
 The final line depends on $x_t$ and $x_{t+k}$ only through $\phi(x_t)$ and $\phi(x_{t+k})$, respectively, so if $\phi_\theta = \phi$, then a function $f^*$ can be constructed such that $ f_i^*(\phi_\theta(x_t), \phi_\theta(x_{t+k}); k) =  \Pr(\pi_i | x_t, x_{t+k}) $, as desired.
We now prove that \textit{any} encoder $\phi'$ which minimizes $\mathcal{L}_\method$ is at least as representationally powerful as $\phi$, in the sense that there exists a function $\sigma$ such that $\forall x,\,\,\sigma(\phi'(x)) = \phi(x)$.

Consider any $\phi'$ such that no such $\sigma$ exists. Then, for some pair $x,x'\in \mathcal{X}, \phi'(x) = \phi'(x')$, but  $\phi(x) \neq \phi(x')$. Let $s = \phi(x), s' = \phi(x'),e = \phi_e(x), e' = \phi(e')$.  Then, by Equation \ref{eq:dynamics_diff_assumption}, we have that for some $i,j\in [N]$, and some $s'' \in \mathcal{S}$:
\begin{equation}
    \frac{\Pr_{\pi_i}(s_{t+k} = s | s_{t} = s'')}{\Pr_{\pi_i}(s_{t+k} = s' | s_{t} = s'')} \neq  \frac{\Pr_{\pi_j}(s_{t+k} = s | s_{t} = s'')}{\Pr_{\pi_j}(s_{t+k} = s' | s_{t} = s'')}. \label{eq:restate_policy_diff_assumption}
\end{equation}
Choose any $e'' \in \mathcal{E}$, and $x'' \in \text{Support}(\mathcal{Q}(s'',e''))$. By the assumption that $\mathcal{T}_e$ has a positive transition matrix, $\Pr(e_{t+k} =e| e_t = e'')$ and $\Pr(e_{t+k} =e'| e_t = e'')$ are nonzero; multiplying both sides of Equation \ref{eq:restate_policy_diff_assumption} by the same nonzero value yields:
\begin{equation}
\begin{split}
\frac{\Pr_{\pi_i}(s_{t+k} = s | s_{t} = s'')}{\Pr_{\pi_i}(s_{t+k} = s' | s_{t} = s'')} \cdot \frac{\Pr_\mathcal{Q}(x|s,e)\cdot \Pr(e_{t+k} =e| e_t = e'') }{\Pr_\mathcal{Q}(x'|s',e')\cdot \Pr(e_{t+k} =e'| e_t = e'') } & \neq \\ \frac{\Pr_{\pi_j}(s_{t+k} = s | s_{t} = s'')}{\Pr_{\pi_j}(s_{t+k} = s' | s_{t} = s'')} \frac{\Pr_\mathcal{Q}(x|s,e)\cdot \Pr(e_{t+k} =e| e_t = e'') }{\Pr_\mathcal{Q}(x'|s',e')\cdot \Pr(e_{t+k} =e'| e_t = e'') }.&  \\
\end{split}
\end{equation}
%furthermore, by the irreducibility of the endogenous state Markov chains for both policies, 
Applying the definition of Ex-BMDP dynamics, this simplifies to:
\begin{equation}
    \frac{\Pr_{\pi_i}(x_{t+k} = x | x_{t} = x'')}{\Pr_{\pi_i}(x_{t+k} = x' | x_{t} = x'')} \neq  \frac{\Pr_{\pi_j}(x_{t+k} = x | x_{t} = x'')}{\Pr_{\pi_j}(x_{t+k} = x' | x_{t} = x'')}.  \label{eq:sym_proof_x_cond}
\end{equation}
By the irreducibility of the endogenous state Markov chains for both policies, $s''$ has nonzero probability in $\mu^i_s$ and $\mu^j_s$, and consequently $\Pr_{\pi_i}(x_t = x''), \Pr_{\pi_j}(x_t = x'') > 0$. Multiplying the left-hand side of Equation \ref{eq:sym_proof_x_cond} by $\frac{\Pr_{\pi_i}(x_t = x'')}{\Pr_{\pi_i}(x_t = x'')}  (=1)$ and the right-hand side by  $\frac{\Pr_{\pi_j}(x_t = x'')}{\Pr_{\pi_j}(x_t = x'')}  (=1)$ yields:

\begin{equation}
    \frac{\Pr_{\pi_i}(x_{t+k} = x \land  x_{t} = x'')}{\Pr_{\pi_i}(x_{t+k} = x' \land x_{t} = x'')} \neq  \frac{\Pr_{\pi_j}(x_{t+k} = x \land  x_{t} = x'')}{\Pr_{\pi_j}(x_{t+k} = x' \land  x_{t} = x'')}.
\end{equation}
Applying Bayes' rule to both sides and cancelling like terms gives:

\begin{equation}
    \frac{\Pr(\pi_i|x_{t+k} = x \land  x_{t} = x'')  }{\Pr(\pi_i|x_{t+k} = x' \land x_{t} = x'') } \neq   \frac{\Pr(\pi_j|x_{t+k} = x \land  x_{t} = x'')  }{\Pr(\pi_j|x_{t+k} = x' \land x_{t} = x'') } .
\end{equation}
Multiplying both sides by $\frac{\Pr(\pi_i|x_{t+k} = x' \land x_{t} = x'') } {\Pr(\pi_j|x_{t+k} = x \land  x_{t} = x'')  }$ (which is nonzero by the coverage assumption):

\begin{equation}
    \frac{\Pr(\pi_i|x_{t+k} = x \land  x_{t} = x'')  }{\Pr(\pi_j|x_{t+k} = x \land  x_{t} = x'')  } \neq   \frac{\Pr(\pi_i|x_{t+k} = x' \land x_{t} = x'') }{\Pr(\pi_j|x_{t+k} = x' \land x_{t} = x'') } .
\end{equation}
Then either $\Pr(\pi_i|x_{t+k} = x \land  x_{t} = x'') \neq \Pr(\pi_i|x_{t+k} = x' \land  x_{t} = x'')$; or $\Pr(\pi_j|x_{t+k} = x \land  x_{t} = x'') \neq \Pr(\pi_j|x_{t+k} = x' \land  x_{t} = x'')$; or both. Without loss of generality, if $\Pr(\pi_i|x_{t+k} = x \land  x_{t} = x'') \neq \Pr(\pi_i|x_{t+k} = x' \land  x_{t} = x'')$ but $\phi'(x) = \phi'(x')$, then $\forall f$, either  $f_i(\phi'(x''), \phi'(x); k) \neq \Pr(\pi_i | x_t=x'', x_{t+k} =x)$ or $f_i(\phi'(x''), \phi'(x'); k) \neq \Pr(\pi_i | x_t=x'', x_{t+k} =x')$. By construction, the pairs $(x_t=x'', x_{t+k} =x')$ and  $(x_t=x'', x_{t+k} =x)$ both occur with nonzero probability, so $f_i(\phi'(x_{t}), \phi'(x_{t+k}); k) $ cannot equal  $\Pr(\pi_i | x_t, x_{t+k})$ over the entire support. Then no choice of $f$ allows the cross-entropy loss to achieve its minimum value.

 \end{proof}

\clearpage
\section{Description of CRAFT~\citep{levine2025offline} Algorithm and Comparison to \method{}}
\label{sec:craft_full}
\subsection{Description}
\method is inspired by CRAFT~\citep{levine2025offline} but significantly extends its applicability by relaxing core assumptions. For comparison, we give a high-level description of CRAFT.
\\ \\
\begin{assumption}
We are given two datasets, $\tau_A$ and $\tau_B$, containing observation-only trajectories of an Ex-BMDP with discrete and deterministic endogenous dynamics, one collected by agent $A$ and $B$, respectively.
\end{assumption}
\begin{assumption}
Each trajectory contained in $\tau_A$ and $\tau_B$ start in the same endogenous state.
\label{ass:starting_state}
\end{assumption}

Each trajectory is treated as a sequence of consecutive observation pairs,
i.e., \((x_1, x_2), (x_2, x_3), \ldots, (x_{H-1}, x_H)\).
At each time step \(h\), the possible latent endogenous states are denoted
by \(s_h, s_h', s_h'', \ldots\). 

\begin{assumption}
For $\alpha > 0$ with fixed $s_h$ and distinct $s_{h+1}$ and $s_{h+1}'$, we assume:
\[
\left|
\ln \left(
\frac{
\left|\mathcal{D}_A(s_h, s_{h+1})\right|
}{
\left|\mathcal{D}_B(s_h, s_{h+1})\right|
}
\right)
-
\ln \left(
\frac{
\left|\mathcal{D}_A(s_h, {s'}_{h+1})\right|
}{
\left|\mathcal{D}_B(s_h, {s'}_{h+1})\right|
}
\right)
\right|
\geq \alpha.
\]
\end{assumption}
Conditioned on each observation pair $(x_h, x_{h+1})$, learn a classifier $f_h$ to predict the probability of being collected by either agent $A$ or agent $B$. The classification represented is not  represented as binary, but rather via a \textit{log-odds ratio} of the probability of being collected by agent $A$ or agent $B$. Formally, $f_h$ predicts the following:
\[
\ln \left(
\frac{
\Pr\!\left[(x_h, x_{h+1}) \in (\tau_A)_{h,h+1} \mid (x_h, x_{h+1}) \in (\tau_A \uplus \tau_B)_{h,h+1}\right]
}{
\Pr\!\left[(x_h, x_{h+1}) \in (\tau_B)_{h,h+1} \mid (x_h, x_{h+1}) \in (\tau_A \uplus \tau_B)_{h,h+1}\right]
}
\right).
\]
This is achieved by training each classifier $f_h$ to minimize the following loss function~\citep{levine2025offline}:
\begin{equation}
\begin{aligned}
\mathcal{L}(f_h) :=\;&
\sum_{(x_h, x_{h+1}) \in (\tau_A)_{h,h+1}}
\ln\!\left(1 + e^{-f(x_h, x_{h+1})}\right) +
\sum_{(x_h, x_{h+1}) \in (\tau_B)_{h,h+1}}
\ln\!\left(1 + e^{f(x_h, x_{h+1})}\right).
\end{aligned}
\label{eq:craft_loss}
\end{equation}
In the limit of infinite data, the optimal $f_h$ will return:
\[
f_h^*(x_h, x_{h+1}) \to
\ln \left(
\frac{
\left|\mathcal{D}_A^*\left(\phi_h^*(x_h), \phi_{h+1}^*(x_{h+1})\right)\right|
}{
\left|\mathcal{D}_B^*\left(\phi_h^*(x_h), \phi_{h+1}^*(x_{h+1})\right)\right|
}
\right).
\]
After minimizing \cref{eq:craft_loss} at each timestep $h$, \citet{levine2025offline} shows that transitions $(x_h, x_{h+1})$ corresponding to the same endogenous states will produce distinct clusters of values of $f(x_h, x_{h+1})$. Due to this clustering and \Cref{ass:starting_state}, the clusters associated with observation pairs at $h=1$, $(x_1, x_2)$ , directly and uniquely represent each possible endogenous state at $h=2$ (e.g., $s_2, s_2', s_2'', \hdots$). CRAFT then progresses to the next timestep $h=2$ by now considering only observation pairs that start a particular $s_2$ (denoted as \pairs{s_2}).
CRAFT analyzes the spectrum of values produced by the classification of \pairs{s_2}. We expect to see distinct clusters of values of $f_2(x_2, x_3)$ for all pairs in \pairs{s_2}. This clustering is done for each subset \pairs{s_2}, \pairs{s_2'}, etc. After identifying the possible latent successors of each \(s_2' \in S_2\) separately, CRAFT determines whether successor states associated with distinct states \(s_2, s_2',s_2'' \in S_2\) correspond to the same latent state \(s_3 \in S_3\). This can be accomplished by learning binary classifiers between the observations \(x_3\) appearing in the corresponding observation-pair sets. If the observations are indistinguishable, then the observation-pair sets correspond to the same latent state. If they are perfectly distinguishable, then they correspond to distinct latent states. Now, all the distinct latent states at $h=3$ have been identified and we can continue to $h=4$ in the same manner. Finally, encoders $\phi_h$ are trained at each step to predict the newly identified latent endogenous states.

\textbf{Both the application and sample efficiency guarantees of CRAFT necessitate both identical starting states for all trajectories and discrete, deterministic endogenous MDP. In this work, we relax these core assumptions.} A complete and formal description of CRAFT can be found in \citet{levine2025offline}.

\clearpage
\subsection{Comparison to \method{}}
% Include from the repository root with \input{docs/craft_cardpol_gridworld}.
% The parent document needs the booktabs and graphicx packages.
\label{sec:craft-cardpol-gridworld}

\begin{figure}[H]
  \centering
  \includegraphics[width=\linewidth]{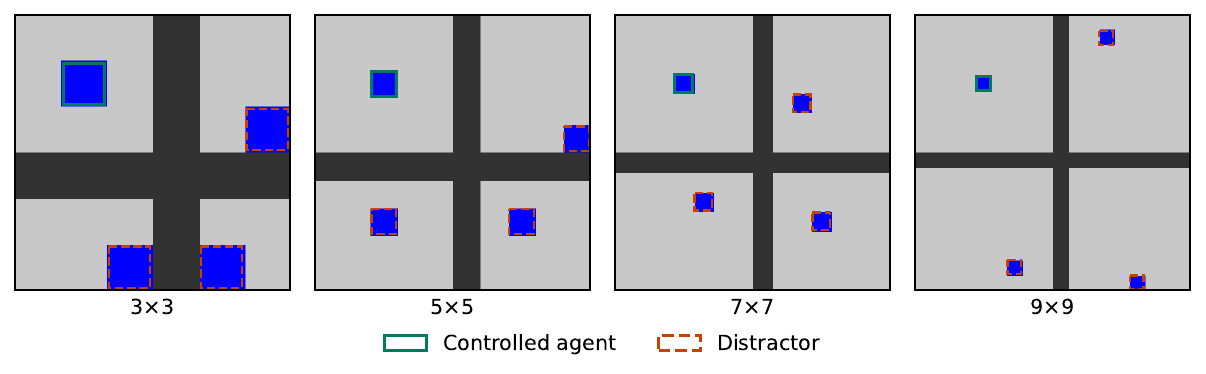}
  \caption{Example RGB observations with a fixed controllable-agent position
  and varying distractor positions. The controllable agent occupies the
  upper-left chamber.}
  \label{fig:craft-cardpol-gridworld}
\end{figure}

We compare CARDPol and CRAFT on recovering the position of a controllable
agent from RGB observations containing three independently moving distractor
agents. The environment consists of four chambers arranged in a $2 \times 2$
layout, with one agent per chamber (Figure~\ref{fig:craft-cardpol-gridworld}).
We evaluate chamber sizes of $3 \times 3$, $5 \times 5$, $7 \times 7$, and
$9 \times 9$. The controllable agent follows one of two $\epsilon$-greedy
policies ($\epsilon = 0.1$) that seek the top-left or top-right corner of its
chamber. The endogenous state is the controllable agent's grid position.

For each chamber size and seed, we train both methods for 3,000 updates on the
same trajectories, using identically initialized IMPALA encoders with
64-dimensional outputs. We freeze the encoders and fit an ordinary least-squares
probe to predict the agent's coordinates. We also fit $k$-means with one cluster
per grid cell and use Hungarian matching to map clusters to cells. The random baseline assigns each unique
image an independent 64-dimensional standard Gaussian feature vector and uses the same evaluation procedure.

\begin{table}[H]
  \centering
  \caption{Linear position decoding on held-out distractor configurations.
  Test $R^2$ is reported as mean $\pm$ sample standard deviation across three seeds.}
  \label{tab:craft-cardpol-position}
  \begin{tabular}{@{}lccc@{}}
    \toprule
    Chamber size & CARDPol & CRAFT & Random \\
    \midrule
    $3 \times 3$ & $0.947 \pm 0.019$ & $0.946 \pm 0.007$ & $-0.306 \pm 0.067$ \\
    $5 \times 5$ & $0.874 \pm 0.007$ & $0.875 \pm 0.045$ & $-0.115 \pm 0.014$ \\
    $7 \times 7$ & $0.897 \pm 0.004$ & $0.848 \pm 0.007$ & $-0.050 \pm 0.003$ \\
    $9 \times 9$ & $0.923 \pm 0.005$ & $0.912 \pm 0.006$ & $-0.023 \pm 0.005$ \\
    \bottomrule
  \end{tabular}
\end{table}
\begin{table}[H]
  \centering
  \caption{Clustering accuracy on held-out distractor configurations.
  Values are mean $\pm$ sample standard deviation
  across three seeds.}
  \label{tab:craft-cardpol-clustering}
  \begin{tabular}{@{}lccc@{}}
    \toprule
    Chamber size & CARDPol (\%) & CRAFT (\%) & Random (\%) \\
    \midrule
    $3 \times 3$ & $77.1 \pm 3.0$ & $86.2 \pm 6.5$ & $11.2 \pm 0.9$ \\
    $5 \times 5$ & $81.2 \pm 6.0$ & $76.9 \pm 6.6$ & $4.3 \pm 0.6$ \\
    $7 \times 7$ & $61.4 \pm 8.1$ & $57.9 \pm 1.1$ & $2.1 \pm 0.1$ \\
    $9 \times 9$ & $54.4 \pm 4.2$ & $66.7 \pm 6.1$ & $1.4 \pm 0.2$ \\
    \bottomrule
  \end{tabular}
\end{table}
Both methods substantially outperform random features on both metrics at every
chamber size. 
Linear decoding scores are nearly identical on the $3 \times 3$
and $5 \times 5$ grids, and CARDPol achieves higher mean $R^2$ on the two larger
grids (Table~\ref{tab:craft-cardpol-position}). Clustering accuracy favors
CARDPol on $5 \times 5$ and $7 \times 7$ and CRAFT on $3 \times 3$ and
$9 \times 9$ (Table~\ref{tab:craft-cardpol-clustering}). Under this matched
protocol, both methods learn image representations from which the controllable
agent's position can be recovered across held-out distractor configurations.
\end{document}